\documentclass[11pt,letterpaper, logo]{mystyle}

\usepackage[utf8]{inputenc}
\usepackage[T1]{fontenc}
\usepackage{hyperref}
\usepackage{url}
\usepackage{booktabs}
\usepackage{amsfonts}
\usepackage{nicefrac}
\usepackage{microtype}
\usepackage{lipsum}
\usepackage{graphicx}
\usepackage{enumitem}
\usepackage[numbers]{natbib}
\usepackage{fontawesome5}
\usepackage{amsmath}
\usepackage{twemojis}
\usepackage{bxcoloremoji}
\usepackage[table]{xcolor}
\usepackage{multirow}
\usepackage{makecell}

\usepackage{subcaption}
\usepackage{wrapfig}
\usepackage{algorithm}
\usepackage{algorithmic}

\usepackage{booktabs,tabularx}

\tcbuselibrary{breakable}
\newtcolorbox[auto counter, number within=section]{promptbox}[2][]{%
  colback=gray!5!white,
  colframe=blue!70,
  title={Prompt Template~\thetcbcounter: #2},
  boxrule=0.3mm,
  left=2mm,
  right=2mm,
  arc=2mm,
  auto outer arc=true,
  fontupper=\fontsize{8}{9.5}\selectfont,
  #1}
\newtcolorbox[auto counter]{casebox}[2][]{%
  colback=gray!5!white,
  colframe=teal!70!black,
  title={Case~\thetcbcounter: #2},
  boxrule=0.3mm,
  left=2mm,
  right=2mm,
  arc=2mm,
  auto outer arc=true,
  fontupper=\fontsize{8}{9.5}\selectfont,
  #1}

\newtheorem{theorem}{Theorem}
\newtheorem{assumption}[theorem]{Assumption}
\newtheorem{definition}[theorem]{Definition}
\newtheorem{lemma}[theorem]{Lemma}
\newtheorem{corollary}[theorem]{Corollary}
\newtheorem{proposition}[theorem]{Proposition}
\newtheorem{remark}[theorem]{Remark}

\newcommand{\ours}{MetaEnv}

\graphicspath{ {./images/} }

\setlist[itemize]{leftmargin=12pt}

\runningtitle{MetaEnv: Learning to Build an Agent-Native World}

\title{MetaEnv: Learning to Build an Agent-Native World}

\author{Zihao Li, Sirui Chen, Xuying Ning, Tianxin Wei, Xiyuan Yang, Jingrui He}
\affiliation{University of Illinois Urbana-Champaign}
\contactlinks{%
  \textcolor{IllOrange}{\faEnvelope[regular]}~\href{mailto:zihaoli5@illinois.edu}{zihaoli5@illinois.edu}, \href{mailto:jingrui@illinois.edu}{jingrui@illinois.edu}%
  \hfill
  \textcolor{IllOrange}{\faGithub}~\href{https://github.com/Violet24K/MetaEnv}{github.com/Violet24K/MetaEnv}}

\begin{document}

\begin{abstract}
While much of AI agent research asks how agents can adapt to the real world, the world is not necessarily well-suited to AI agents. We advance an alternative perspective that the world itself can be adapted to better support AI agents. We introduce \textbf{Agentic World Optimization}, a new optimization paradigm that adapts the interconnected ecosystem of human-oriented environments to the distinct capabilities and constraints of AI agents. As an initial step toward realizing this paradigm in existing human-oriented environments, we introduce \textbf{\ours{}}, an experience-guided framework that uses shared human-centered conventions to motivate experience transfer across environments. \ours{} draws on adaptation experience at two complementary levels: it distills general principles reflecting differences between agents and humans in their capabilities and constraints, and retrieves environment-specific experiences based on similarity to the target environment, combining experience with local exploration to construct environment-specific adapters. Theoretically, we analyze the gain from experience transfer and the expressiveness of \ours{} adapters. We evaluate \ours{} across a diverse set of benchmarks spanning various real-world scenarios. Compared with a range of baselines, \ours{} consistently achieves state-of-the-art performance.
\end{abstract}
\maketitle

\addtocontents{toc}
{\protect\setcounter{tocdepth}{-1}}

\section{Introduction}
\label{sec:intro}

LLM-powered AI agents operate in a digital world built around human ways of perceiving information and taking action \cite{DBLP:journals/tmlr/WeiLLNYZZQLFLAZBLZLQWTX26, DBLP:journals/jair/SagerMYWEENAGS26, DBLP:journals/corr/abs-2609-16679}. Much of current research focuses on improving agents' own capabilities to handle increasingly complex environments \cite{DBLP:journals/corr/abs-2605-18747, DBLP:journals/tmlr/HuangZLBCFPTWWWXYYYYZZZ26, chen2024survey, chen2026recursive}. Yet what an intelligent agent can accomplish also depends on the world in which it acts. Humans and AI agents differ fundamentally in their capabilities and constraints, so a world suited to human users need not be equally suited to agents \cite{binz2023using, DBLP:journals/corr/abs-2510-22780, DBLP:journals/corr/abs-2503-06072}. This creates an asymmetry: the world has been adapted around its human users, while agents are primarily expected to adapt themselves to that world.

In biological systems, Niche Construction Theory \cite{odling1996niche, laland2016introduction} offers a complementary perspective on adaptation: organisms are shaped by their environments, but they also actively modify those environments, reshaping the conditions under which they live and evolve. This reciprocal relationship motivates us to reconsider the role of AI agents in a human-built world. Beyond learning to operate within existing conditions, agents could also identify and reshape aspects of their surroundings that limit their effectiveness. This motivates our central research question:

\vspace{-3mm}
\begin{center}{
\centering\textit{\textbf{
Can AI agents learn how to build a better ``world'' for themselves?
}}
}

\end{center}
\vspace{-3mm}
Here, the \textit{world} refers to an open-ended collection of interconnected human-oriented environments. These environments shape how agents access information, express actions, and receive feedback. We introduce \textbf{agentic world optimization}, an optimization paradigm that adapts these environments to AI agents and makes task execution more effective for agents.
The open-ended nature of the \textit{world} further raises the challenge of using experience from adapting existing environments to guide the adaptation of new ones.

To this end, our starting hypothesis is that adaptation experience contains both general and environment-specific knowledge. Some lessons reflect an agent’s capabilities and constraints across environments, while others depend on the structure and task requirements of a particular environment. Shared human-centered conventions create opportunities to transfer these local lessons between related environments, but differences in their implementations require each adaptation to be reconsidered in context. We propose \textbf{\ours{}}, an experience-guided framework that draws on prior adaptations
at two complementary levels. At the general level, \ours{} distills recurring findings about agents' capabilities and constraints across environments into reusable optimization principles.
At the environment-specific level, it retrieves relevant adaptation experience based on similarity to the target environment. \ours{} combines both forms of experience with local exploration to construct adapters tailored to the target environment.

\begin{figure*}[t]
    \centering
    \includegraphics[width=\linewidth,trim=0 0 35 0,clip]{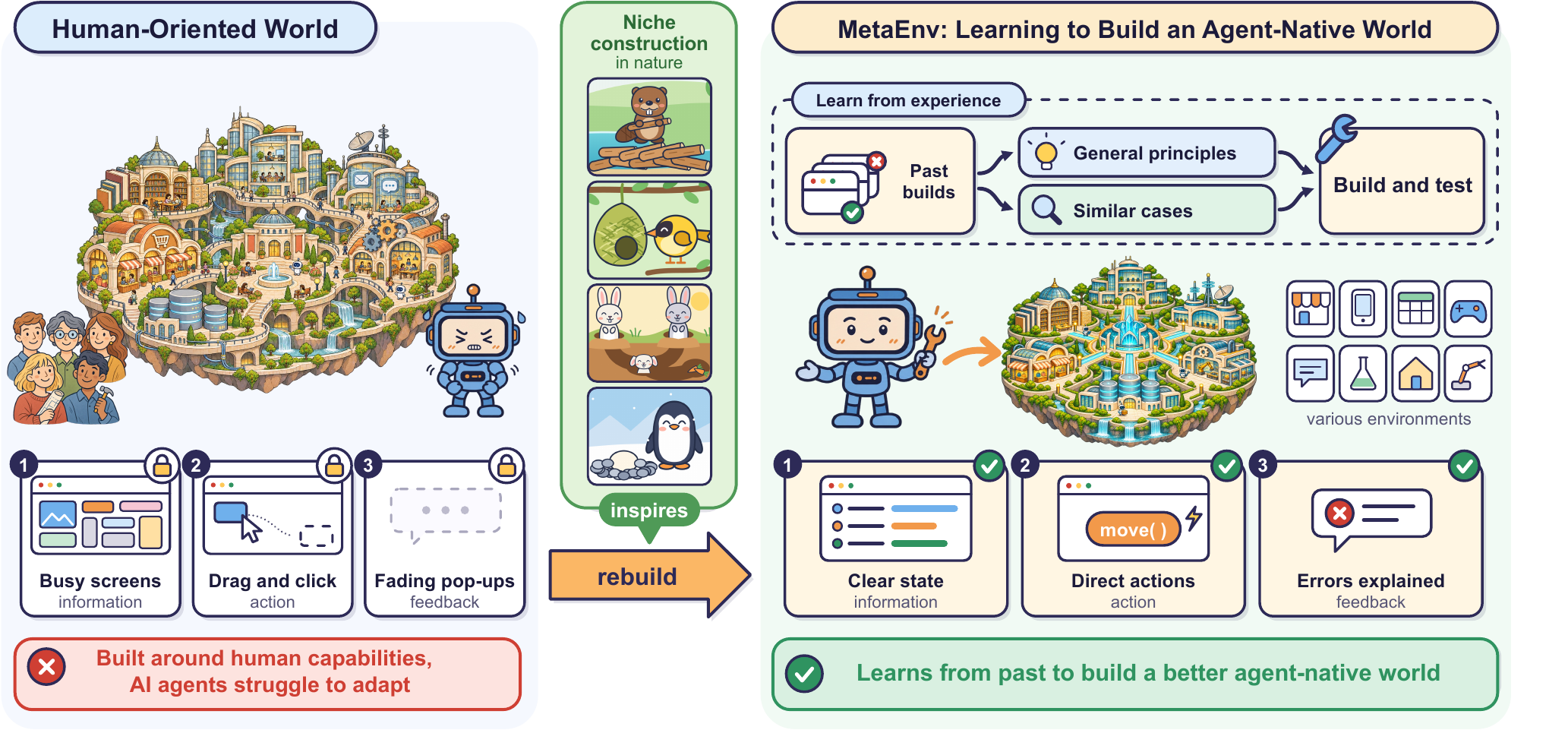}
    \caption{
\textbf{From a human-oriented world to agentic world optimization.}
Left: The digital world has been shaped around human capabilities, while AI agents are largely expected to adapt to its existing conditions.
Middle: \textit{Niche construction theory} emphasizes that organisms are shaped by their environments and also actively reshape them \cite{odling1996niche, laland2016introduction}.
Right: \textit{Agentic world optimization} reshapes the world to better suit agents.
}
\label{fig: main}
\vspace{-5mm}
\end{figure*}

We instantiate \ours{} through agent-side adaptations of the interfaces between a fixed language-model backbone and its environments, providing a practical way to investigate agentic world optimization without modifying the underlying applications.
Across eight benchmarks with GPT-6 Luna, \ours{} improves the average benchmark score by 15.3\% over the best-performing baseline.

Our contributions are summarized as follows:
\begin{itemize}
    \item We introduce \textit{agentic world optimization}, a new optimization paradigm that adapts human-oriented environments to the capabilities and constraints of AI agents to support more effective task execution.
    \item We propose \textit{\ours{}}, an experience-guided framework that combines general principles and environment-specific experience to guide agent-side adaptations of new environments.
    \item We conduct experiments across various scenarios to evaluate \ours{}, demonstrating the improved performance from enabling the agent to interact with the environments more effectively.
\end{itemize}

\section{Preliminary}
\label{sec:preliminary}

\textbf{World.}
We denote the world by $\mathcal{W}$, an open-ended collection of interconnected, human-oriented environments. Each environment is denoted by $w \in \mathcal{W}$. For example, the Web can be viewed as a world whose environments are individual websites. Each environment has its own underlying states and functionality, and we use $\mathcal{D}_w$ as the distribution of task objectives $q$ that are pursued on $w$.

\textbf{Actors.}
An actor $u$ is an entity that interacts with environments in $\mathcal{W}$ to accomplish a task objective $q$. An actor may be a human or an AI agent. We describe its action selection by a policy $\pi_u$,
\begin{equation}
    a_t \sim \pi_u(\cdot \mid q, h_t^u),
\end{equation}
where $h_t^u$ denotes the interaction history available to actor $u$ at step $t$, and $a_t$ is its selected action. We denote a representative human actor as $u_{\mathrm{H}}$ and an AI agent as $u_{\mathrm{A}}$, whose policy is realized by an LLM backbone \cite{DBLP:journals/fcsc/WangMFZYZCTCLZWW24, DBLP:journals/corr/abs-2503-21460}. We denote by $\mathcal{U}_{\mathrm{H}}$ and $\mathcal{U}_{\mathrm{A}}$ the sets of actors that are realizable under human and agent capabilities and constraints, respectively.

\textbf{Interfaces and interaction.}
An actor does not act on the state of an environment directly, but through an \emph{interface} $I$.
We use $\mathcal{I}_w$ as the set of interfaces that expose the functionality of $w$, and $I_w^0 \in \mathcal{I}_w$ as the \emph{human-native} interface with which $w$ was built initially (for human actors). The interface shapes the history $h_t^u$ and the available actions $a_t$, so the behavior of an actor on $w$ depends on $I$ even with fixed policy $\pi_u$. Let $\mathcal{S}_w$ denote the state space of $w$. When actor $u$ pursues task $q$ on $w$ through $I$, each action $a_t$ is executed on the environment and moves it from its current state $s_t\in\mathcal{S}_w$ to a next state $s_{t+1}$, until the interaction ends at some step $T$. We call the resulting sequence of states
\begin{equation}
\label{eq:trajectory}
    \xi=(s_0,s_1,\dots,s_T)
\end{equation}
the \emph{environment-level trajectory}.
Since actions are sampled from $\pi_u$, the trajectory follows a distribution that depends on the actor, the interface, and the task, which we denote as $\xi\sim P_w^{u,I}(\cdot\mid q)$.
A score $\sigma_w(q,\xi)\in[0,1]$ measures how well the trajectory accomplishes $q$, with $1$ for success and $0$ for failure.
The corresponding loss to minimize is $\ell_w(q,\xi)=1-\sigma_w(q,\xi)$.
The \emph{risk} of actor $u$ on environment $w$ under interface $I$ is the expected loss
\begin{equation}
\label{eq:risk}
    R_w(u,I)=\mathbb{E}_{q\sim\mathcal{D}_w}\,\mathbb{E}_{\xi\sim P_w^{u,I}(\cdot\mid q)}\big[\ell_w(q,\xi)\big].
\end{equation}
The risk depends on both the actor and the interface, and it can be reduced from either side.

\textbf{A human-oriented world.}
The environments in $\mathcal{W}$ were built for human actors, over a long history of people developing the world around their own needs. Along the way, their interfaces have been refined through sustained human use, and people have in turn formed conventions around them. The world and its human users are in this sense co-adapted, which we state as follows.

\begin{assumption}[Human-oriented world]
\label{ass:human_world}
For every environment $w\in\mathcal{W}$, the human-native interface and the human actor are adapted to each other up to a slack $\varepsilon_{\mathrm{H}}\ge 0$:
\begin{equation}
\label{eq:human_world}
    R_w(u_{\mathrm{H}},I_w^0)\;\le\;\inf_{I\in\mathcal{I}_w}R_w(u_{\mathrm{H}},I)+\varepsilon_{\mathrm{H}}
    \qquad\text{and}\qquad
    R_w(u_{\mathrm{H}},I_w^0)\;\le\;\inf_{u\in\mathcal{U}_{\mathrm{H}}}R_w(u,I_w^0)+\varepsilon_{\mathrm{H}} .
\end{equation}
\end{assumption}

The first inequality says that the world has been shaped for its human users; the second, that these users have learned to operate in it. Neither says anything about an actor outside $\mathcal{U}_{\mathrm{H}}$. We do not require $\varepsilon_{\mathrm{H}}$ to be small, as human actors may still make many errors in an environment.

\begin{assumption}[Actor-dependent interaction]
\label{ass:actor_dist}
Human and agent actors have different capabilities and constraints, $\mathcal{U}_{\mathrm{H}}\neq\mathcal{U}_{\mathrm{A}}$. For the same environment $w$, interface $I$, and task $q$, the distributions $P_w^{u_{\mathrm{H}},I}(\cdot\mid q)$ and $P_w^{u_{\mathrm{A}},I}(\cdot\mid q)$ over environment-level trajectories are in general different, and no relationship between them is assumed.
\end{assumption}

Together, Assumptions~\ref{ass:human_world} and~\ref{ass:actor_dist} explain why a human-oriented world need not suit an agent (Appendix~\ref{app:theory_human} gives a formal statement).
For example, rescheduling a meeting by dragging it across a calendar is effortless for a human, but an agent must work out exact screen coordinates for the drag. The assumptions do not suggest that an agent should imitate human actors, as an agent may accomplish a task through trajectories that no human would produce, and with a suitable interface it may even outperform human actors. We therefore never treat closeness to human behavior as an objective.

\section{Agentic World Optimization}
\label{sec:awo}
Research on AI agents has largely pursued the second inequality in \eqref{eq:human_world} for agents, improving the actor while the world is held fixed, i.e., $\mathrm{minimize}_{u\in\mathcal{U}_{\mathrm{A}}}R_w(u,I_w^0)$. We introduce agentic world optimization, a complementary problem corresponding to the first inequality, which seeks interfaces that suit the agent. 

\begin{definition}[Agentic world optimization]
\label{def:awo}
In general, given an agent $u_{\mathrm{A}}$, the goal of agentic world optimization on an environment $w\in\mathcal{W}$ is to minimize the risk of the agent over the interfaces of $w$,
\begin{equation}
\label{eq:awo}
    \underset{I\in\mathcal{I}_w}{\mathrm{minimize}}\;\;R_w(u_{\mathrm{A}},I).
\end{equation}
More specifically, an \emph{adaptation method} $f$ pursues this goal.
It holds an experience library $\mathcal{L}$ gathered on a set of previously seen environments, which we call \emph{sources} ($\mathcal{L}$ may be empty at the beginning). For a new environment $w$, let $x_w$ denote the information about $w$ that is available when it is adapted.
The method returns an interface $\hat{I}_w=f(x_w,\mathcal{L})\in\mathcal{I}_w$. With $\rho$ being the distribution of environments that the agent encounters, the method is evaluated by its risk over the world,
\begin{equation}
\label{eq:awo_world}
    R_{\mathcal{W}}(u_{\mathrm{A}},f)=\mathbb{E}_{w\sim\rho}\big[R_w\big(u_{\mathrm{A}},\hat{I}_w\big)\big]=\mathbb{E}_{w\sim\rho}\big[R_w\big(u_{\mathrm{A}},f(x_w,\mathcal{L})\big)\big].
\end{equation}
\end{definition}
The library is constructed on source environments available for training, where tasks and their evaluators can be accessed. Candidate adaptations are applied on these environments, and the agent executes tasks through the resulting interfaces. The adaptation attempts, execution observations, and evaluator feedback are recorded in $\mathcal{L}$ as experience for adapting subsequent environments. When $\mathcal{L}$ is empty, every environment is adapted from scratch. When it is not, the question is how the experience from the sources should be used on a target. 
If $f$ is randomized, the expectation in \eqref{eq:awo_world} is also taken over its output. In the remainder of the paper, the agent $u_{\mathrm{A}}$ is fixed, and we write $R_w(I)=R_w(u_{\mathrm{A}},I)$ and $P_w^{I}=P_w^{u_{\mathrm{A}},I}$.

With the agent, the tasks $\mathcal{D}_w$, and the loss $\ell_w$ held fixed, we define the \emph{optimality gap} of an interface $I\in\mathcal{I}_w$:
\begin{equation}
\label{eq:gap}
    \Delta_w(I)=R_w(u_{\mathrm{A}},I)-\inf_{I'\in\mathcal{I}_w}R_w(u_{\mathrm{A}},I')\;\ge\;0.
\end{equation}
Minimizing the risk in \eqref{eq:awo} is the same as making this gap as small as possible.
In the following proposition, we restate this gap by comparing with the human actor under the human-native interface.

\begin{proposition}[Decomposition of the optimality gap]
\label{prop:gap}
For an environment $w\in\mathcal{W}$, let $R_w^\star(u)=\inf_{I\in\mathcal{I}_w}R_w(u,I)$ denote the best risk that an actor $u$ can reach on $w$.
For every interface $I\in\mathcal{I}_w$,
\begin{equation}
\label{eq:gap_decomp}
    \underbrace{\Delta_w(I)}_{\text{optimality gap}}
    \;=\;\underbrace{R_w(u_{\mathrm{A}},I)-R_w(u_{\mathrm{H}},I_w^0)}_{\text{current performance gap}}
    \;-\;\underbrace{\big(R_w^\star(u_{\mathrm{A}})-R_w^\star(u_{\mathrm{H}})\big)}_{\text{human-agent capability gap}}
    \;+\;\underbrace{R_w(u_{\mathrm{H}},I_w^0)-R_w^\star(u_{\mathrm{H}})}_{\text{human slack}} .
\end{equation}
\end{proposition}

Of the three terms, only the \emph{current performance gap} depends on $I$, so it is the term that agentic world optimization reduces. The \emph{human-agent capability gap} is what remains when each actor is given an oracle interface. It is fixed once the agent is fixed, and only a better agent can reduce it. The \emph{human slack} is the suboptimality of the human-native interface for the human actor, which Assumption~\ref{ass:human_world} bounds by $\varepsilon_{\mathrm{H}}$. Agentic world optimization therefore lets a fixed agent perform as well as its capability allows.

\section{\ours{}}
\label{sec:method}

\begin{figure*}[t]
    \centering
    \includegraphics[width=\linewidth]{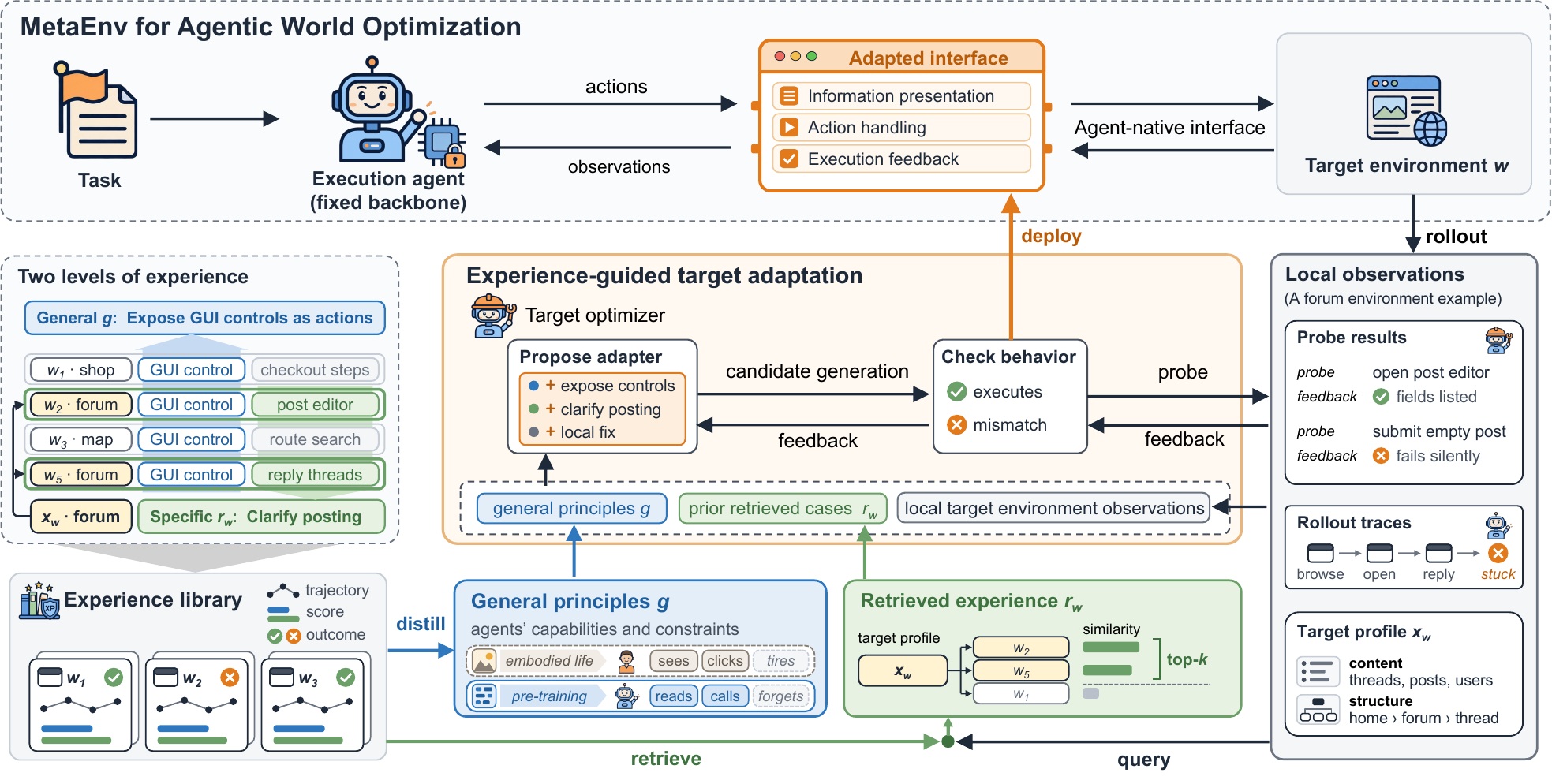}
    \caption{
\textbf{Overview of \ours{}.}
\ours{} combines general principles $g$, retrieved environment-specific experience $r_w$, and local exploration to construct and refine an environment-specific interface adapter.
The adapter yields an adapted interface $\hat{I}_w$ for task execution with a fixed language-model backbone.
    }
    \label{fig:h2a_method}
    \vspace{-5mm}
\end{figure*}

\ours{} instantiates agentic world optimization through two key design choices, as illustrated in Figure~\ref{fig:h2a_method}.

\textbf{Experience transfer.}
Human-oriented environments have been shaped around human capabilities and patterns of interaction. This shared origin motivates the expectation that adapting different environments for agents can reveal reusable principles. \ours{} therefore draws on prior adaptation experience at two complementary levels. It distills general principles about agents' capabilities and constraints across environments and retrieves relevant environment-specific experience to inform a new adaptation.

\textbf{Interface adapters.}
Building on the interface $I_w^0$ defined in Section~\ref{sec:preliminary}, \ours{} constructs an agent-side interface adapter for each target environment $w$. The adapter mediates the agent's use of the existing interface, yielding an adapted interface $\hat{I}_w$ while keeping the language-model backbone and underlying application unchanged. Different environments can have distinct adapters.
This design supports black-box adaptation without requiring access to the environment's implementation, while also allowing the optimizer to use additional internal information in gray-box or white-box settings.

Formally, \ours{} is an adaptation method in the sense of Definition~\ref{def:awo}, with $\mathcal{L}$ the library of source experience and $x_w$ the information available about a target $w$.
As the method $f$ in \eqref{eq:awo_world}, it consists of three steps: it distills general principles $g$, retrieves environment-specific experience $r_w$, and passes both to an optimizer $O_w$, which constructs an adapter and thereby induces the adapted interface:
\begin{equation}
\label{eq:h2a}
    g=G(\mathcal{L}),\qquad r_w=\mathrm{Retrieve}_\lambda(x_w,\mathcal{L}),\qquad f(x_w,\mathcal{L})=\hat{I}_w\sim O_w\big(\cdot\mid g,r_w\big).
\end{equation}
Here, $G$ denotes distillation and $\lambda$ specifies the retrieval configuration. The environment-indexed optimizer $O_w$ includes local exploration and revision under the information and interaction budget available on $w$.

\subsection{Experience Transfer}
\label{sec:h2a_experience}
\label{sec:theory}

The experience library $\mathcal{L}$ constructed on source environments records their characteristics, prior adaptation attempts, the resulting execution observations and evaluation outcomes. \ours{} draws two complementary forms of experience from this library: (1) the distillation process $G$ abstracts recurring findings across sources into general principles $g$ that reflect agents' capabilities and constraints, such as the need for informative feedback when operation results are ambiguous; (2) the retrieval component selects environment-specific experience $r_w$ using the target's observed content and structure $x_w$, providing concrete references relevant to its functionality.

We formalize the benefit of experience as follows. An \emph{experience rule} $h$ turns the target information $x_w$ and the library $\mathcal{L}$ into the context $h(x_w;\mathcal{L})=(g,r_w)$. Let $J_w(z)=\mathbb{E}_{I\sim O_w(\cdot\mid z)}[R_w(I)]$ be the expected risk after adaptation with context $z$. The \emph{transfer gain} of $h$ is the expected reduction in risk compared with adapting without experience, $\mathcal{G}(h;\mathcal{L})=\mathbb{E}_{w\sim\rho}[J_w(\varnothing)-J_w(h(x_w;\mathcal{L}))]$.
The transfer gain can be estimated on \emph{calibration environments}, whose tasks and evaluator are accessible. On such an environment $w_i$, a \emph{paired replay} adapts twice under the same constraints, once without experience and once with $h$. The reduction in loss is the \emph{measured gain} $\widehat{\Gamma}_i(h)\in[-1,1]$, an unbiased estimate of the gain of $h$ on $w_i$.
The following theorem characterizes the benefit from experience transfer.
\begin{theorem}[Transfer gain of experience]
\label{thm:main}
Let the calibration environments $w_1,\dots,w_n$ and the target be drawn i.i.d.\ from $\rho$, let the library $\mathcal{L}$ be independent of all of them, let replays be independent across environments, and let $\pi$ be a distribution over a countable set of rules that is chosen independently of $w_1,\dots,w_n$.
With probability at least $1-\delta$, simultaneously for all rules $h$ with $\pi(h)>0$,
\begin{equation}
\label{eq:main}
    \mathcal{G}(h;\mathcal{L})\;\ge\;\frac1n\sum_{i=1}^n\widehat{\Gamma}_i(h)\;-\;\sqrt{\frac{2\big(\ln\frac{1}{\pi(h)}+\ln\frac{1}{\delta}\big)}{n}} .
\end{equation}
(Proof in Appendix~\ref{app:theory_main}, Theorem~\ref{thm:app_main})
\end{theorem}
The subtracted term in \eqref{eq:main} decreases at the rate $1/\sqrt{n}$. Since each measured gain has expectation $\mathcal{G}(h;\mathcal{L})$, the right-hand side equals $\mathcal{G}(h;\mathcal{L})$ minus this term in expectation, so the lower bound on the transfer gain rises toward $\mathcal{G}(h;\mathcal{L})$ as more calibration environments are used.

\subsection{Agent-Side Interface Adapters}
\label{sec:h2a_interface}

Each target environment can have its own adapter. As shown in Figure~\ref{fig:h2a_method}, an adapter can affect three aspects of interaction. \emph{Information presentation} determines how available content and operation descriptions reach the agent. \emph{Action handling} exposes or implements operations the agent can invoke, including parameterized operations built from existing environment functionality. \emph{Execution feedback} determines how operation results and errors are returned. 
The optimizer $O_w$ explores the target environment to identify its available operations and interaction bottlenecks, then combines these observations with general principles $g$ and retrieved experience $r_w$ to construct an interface adapter. It tests the adapter through local execution and uses the resulting feedback to revise or remove unsuccessful operations before deployment.

\textbf{Why adapters?}
Adapters operate through the existing interface $I_w^0$ without requiring changes to the environment's implementation, making them applicable in black-box and gray-box settings.
Let $T_w(a,I_w^0)\in\mathcal{I}_w$ denote the interface induced by adapter $a$. It \emph{reproduces} an interface $I$ \emph{within total-variation distance $\varepsilon$} if, at every step that can occur under $I$, the distribution of its response (the resulting state and observation) stays within this distance of that of $I$ (Definition~\ref{def:reproduce}).

\begin{theorem}[Expressiveness of interface adapters]
\label{thm:adapter}
Let episodes have a finite step limit, and let $a$ be an adapter whose interface $T_w(a,I_w^0)$ reproduces an interface $I\in\mathcal{I}_w$ within total-variation distance $\varepsilon$. Then
\begin{equation}
\label{eq:adapter_two}
    \big|R_w\big(T_w(a,I_w^0)\big)-R_w(I)\big|\;\le\;\varepsilon\,\big(1+\bar T_w(I)\big),
\end{equation}
where $\bar T_w(I)$ is the expected number of steps that the agent takes under $I$.
(Proof in Appendix~\ref{app:theory_adapter})
\end{theorem}

Interface adapters thus offer a practical route to agentic world optimization without requiring access to or modification of backend implementations. When near-optimal interfaces can be reproduced through the existing interface, the best achievable adapter retains a controlled gap to the optimal interface risk.

\section{Experiments}
\label{sec:experiments}

\begin{table*}[t]
    \centering
    \caption{\textbf{Overall performance comparison across eight diverse benchmarks.} All scores are on a 0--100 scale, with higher values indicating better performance. Best results are highlighted in bold. \ours{} achieves the best performance on every benchmark among the evaluated methods. Confidence intervals are reported in Appendix~\ref{app:h2a_results}.}
    \label{tab:main_comparison_h2a}
    \renewcommand{\arraystretch}{1.25}
    \setlength{\tabcolsep}{7pt}
    \small
    \resizebox{\textwidth}{!}{%
    \begin{tabular}{lcccccccc}
        \toprule
        \multirow{2}{*}{\textbf{Method}} & \textbf{Website} & \textbf{OS} & \textbf{Workflow} & \textbf{Gaming} & \textbf{Business} & \textbf{Scientific} & \textbf{IoT} & \textbf{Embodied} \\
        & WebHarbor & AndroidWorld & OfficeBench & StarCraft II & $\tau^2$-bench & ScienceWorld & SimuHome & EB-ALFRED \\
        \midrule
        \multicolumn{9}{l}{\textbf{Single-Agent Baselines}} \\
        Default & 60.8 & 37.5 & 39.7 & 0.0 & 67.0 & 61.9 & 67.0 & 75.9 \\
        ReAct~\cite{DBLP:conf/iclr/YaoZYDSN023} & 62.4 & 41.8 & 54.2 & 0.0 & 60.0 & 72.0 & 64.0 & 76.2 \\
        Plan-and-Solve~\cite{DBLP:conf/acl/WangXLHLLL23} & 65.1 & 38.8 & 35.7 & 0.0 & 64.0 & 65.8 & 65.3 & 76.7 \\
        Self-Refine~\cite{DBLP:conf/nips/MadaanTGHGW0DPY23} & 64.2 & 36.6 & 45.7 & 0.0 & 63.0 & 68.0 & 63.0 & 75.9 \\
        \midrule
        \multicolumn{9}{l}{\textbf{Multi-Agent Baselines}} \\
        Multi-Agent Debate~\cite{DBLP:conf/icml/Du00TM24} & 65.4 & 48.3 & 48.3 & 0.0 & 69.0 & 65.4 & 67.3 & 78.2 \\
        AFlow~\cite{DBLP:conf/iclr/ZhangXYTCCZCHWZ25} & 67.4 & 47.4 & 53.3 & 0.0 & 66.0 & 71.8 & 64.7 & 75.2 \\
        DeLM~\cite{DBLP:journals/corr/abs-2606-10662} & 66.5 & 42.2 & 48.7 & 0.0 & 66.5 & 62.6 & 64.0 & 75.9 \\
        \midrule
        \multicolumn{9}{l}{\textbf{Skill-based methods}} \\
        ACE~\cite{DBLP:conf/iclr/ZhangHUMHKRWJLT26} & 63.5 & 41.4 & 14.0 & 0.0 & 53.0 & 65.7 & 66.0 & 79.7 \\
        EvoSkill~\cite{alzubi2026evoskill} & 63.6 & 40.9 & 45.7 & 0.0 & 64.0 & 65.2 & 68.3 & 76.7 \\
        SkillOpt~\cite{DBLP:journals/corr/abs-2605-23904} & 62.5 & 40.9 & 46.3 & 0.0 & 62.0 & 66.5 & 65.3 & 78.2 \\
        \midrule
        \multicolumn{9}{l}{\textbf{Harness-based methods}} \\
        Meta-Harness~\cite{lee2026metaharness} & 62.8 & 45.7 & 45.7 & 0.0 & 73.0 & 75.5 & 69.7 & 76.7 \\
        Evo-Harness~\cite{DBLP:conf/emnlp/WeiSLHLSBNZLLZWDWHL26} & 64.9 & 44.0 & 4.4 & 0.0 & 57.0 & 61.7 & 68.7 & 79.7 \\
        MemoHarness~\cite{DBLP:journals/corr/abs-2607-14159} & 63.9 & 40.5 & 48.5 & 0.0 & 67.0 & 69.6 & 68.3 & 78.9 \\
        \midrule
        \rowcolor{orange!7}
        \textbf{\ours{} (Ours)} & \textbf{72.4} & \textbf{51.3} & \textbf{56.5} & \textbf{33.3} & \textbf{74.5} & \textbf{76.3} & \textbf{72.0} & \textbf{81.7} \\
        \bottomrule
    \end{tabular}%
    }
\end{table*}

In this section, we empirically evaluate the effectiveness of \ours{} across diverse agentic tasks, using GPT-6 Luna as the default language model backbone.
We further examine its performance with a different language model backbone in Section~\ref{sec:ablation}.

\subsection{Setup}
\label{sec:experimental_setup}

\textbf{Benchmarks.}
We evaluate \ours{} on eight benchmarks spanning web interaction, mobile applications, office workflows, strategy games, customer service, scientific experimentation, smart homes, and embodied tasks.
WebHarbor~\cite{wang2026webharbor} provides executable replicas of real websites for browser-based tasks, while AndroidWorld~\cite{rawles2025androidworld} evaluates interaction with applications in an Android environment.
OfficeBench~\cite{DBLP:journals/corr/abs-2407-19056} requires completing workflows across office applications, and StarCraft II~\cite{DBLP:conf/nips/MaMZYLWW024} tests strategic decision-making through a real-world game.
For customer service, $\tau^2$-bench~\cite{DBLP:journals/corr/abs-2506-07982} combines conversations with simulated users and tool use in airline, retail, and telecom domains.
ScienceWorld~\cite{DBLP:conf/emnlp/WangJCA22} involves carrying out elementary-science experiments in an interactive text environment.
SimuHome~\cite{seo2026simuhome} evaluates smart-home control with temporal and environmental constraints, and EB-ALFRED from EmbodiedBench~\cite{DBLP:conf/icml/0010CZZ0WWKML0025} covers instruction-following household tasks in simulation.
Together, these benchmarks expose different interfaces and interaction constraints under which to study agent-side adaptation.

\textbf{Baselines.}
We compare \ours{} with baselines across four categories:
(i) \textbf{Single-Agent Baselines}: Default, ReAct~\cite{DBLP:conf/iclr/YaoZYDSN023}, Plan-and-Solve~\cite{DBLP:conf/acl/WangXLHLLL23}, and Self-Refine~\cite{DBLP:conf/nips/MadaanTGHGW0DPY23};
(ii) \textbf{Multi-Agent Baselines}: Multi-Agent Debate~\cite{DBLP:conf/icml/Du00TM24}, AFlow~\cite{DBLP:conf/iclr/ZhangXYTCCZCHWZ25}, and DeLM~\cite{DBLP:journals/corr/abs-2606-10662};
(iii) \textbf{Skill-based methods}: ACE~\cite{DBLP:conf/iclr/ZhangHUMHKRWJLT26}, EvoSkill~\cite{alzubi2026evoskill}, and SkillOpt~\cite{DBLP:journals/corr/abs-2605-23904};
and (iv) \textbf{Harness-based methods}: Meta-Harness~\cite{lee2026metaharness}, Evo-Harness~\cite{DBLP:conf/emnlp/WeiSLHLSBNZLLZWDWHL26}, and MemoHarness~\cite{DBLP:journals/corr/abs-2607-14159}.

\textbf{Implementation Details.}
We implement \ours{}'s adaptation and evaluation pipelines primarily in Python 3.12.16, with separate environments for benchmark-specific dependencies documented. GPT-6 Luna is accessed through the official OpenAI API, and \ours{} does not update the language-model parameters. Our evaluation infrastructure runs on an Ubuntu 22.04.5 LTS server equipped with two Intel Xeon Gold 6240R CPUs, approximately 1.5\,TiB of RAM, and four NVIDIA Tesla V100 GPUs with 32\,GB of memory each. Language-model inference is served remotely rather than on these GPUs.

\subsection{Main Results}
\label{sec:main_results}

Table~\ref{tab:main_comparison_h2a} compares \ours{} with thirteen baselines across eight benchmarks using GPT-6 Luna. \ours{} achieves the strongest overall performance. Averaging the reported scores equally across benchmarks, \ours{} obtains 64.75, compared with 51.23 for the default agent and 56.14 for the strongest baseline on average. These correspond to relative improvements of 26.4\% and 15.3\%, respectively. \ours{} improves over the default agent on all eight benchmarks and achieves the highest score on every benchmark among the evaluated methods.

\textbf{The benefits extend across diverse interaction settings.} \ours{} improves over the default agent on every benchmark, spanning web and mobile interaction, office workflows, strategy games, customer service, scientific experimentation, smart-home control, and embodied tasks. These gains 
cover different forms of observation, action, and feedback, suggesting that the benefits of agent-side environment adaptation extend beyond a single task domain or interaction format.

\begin{wrapfigure}{r}{0.4\linewidth}
    \centering
    \includegraphics[width=\linewidth]{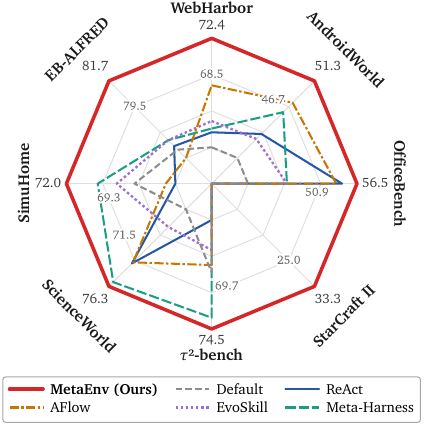}
    \caption{\ours{} achieves the best performance across diverse benchmarks compared with multiple baselines.}
    \label{fig:main_radar}
    \vspace{-\baselineskip}
\end{wrapfigure}

\textbf{\ours{} remains competitive against multiple forms of agent enhancement.}
Although the relative performance of different methods varies across benchmarks, \ours{} exceeds the benchmark-specific best baselines across all eight settings, as illustrated in Figure~\ref{fig:main_radar} for representatives from each baseline category. This broad performance supports agentic world optimization as a practical direction for improving task execution with a fixed language-model backbone. Notably, on StarCraft II, \ours{} achieves a 33.3\% win rate, while all evaluated baselines score 0.0\%, due to their intended actions being incorrectly interpreted and executed.

\textbf{\ours{} shows stronger gains where interaction is more directly shaped by human conventions.} WebHarbor and AndroidWorld stand out among the application benchmarks: \ours{} reaches 72.4 and 51.3, compared with the strongest competing scores of 67.4 and 48.3, respectively. Websites and mobile applications expose interaction structures shaped around human use, making them natural settings in which to examine the value of adapting how agents access information and invoke operations. This pattern is consistent with the motivation that human-oriented interaction design can leave room for agent-side adaptation.

\subsection{What Are Being Optimized?}
\label{sec:interaction_analysis}

Two recurring functions emerged from \ours{} are (1) organizing information for perception and (2) adapting how actions are expressed and executed.

\begin{figure}[t]
    \centering
    \includegraphics[width=\linewidth]{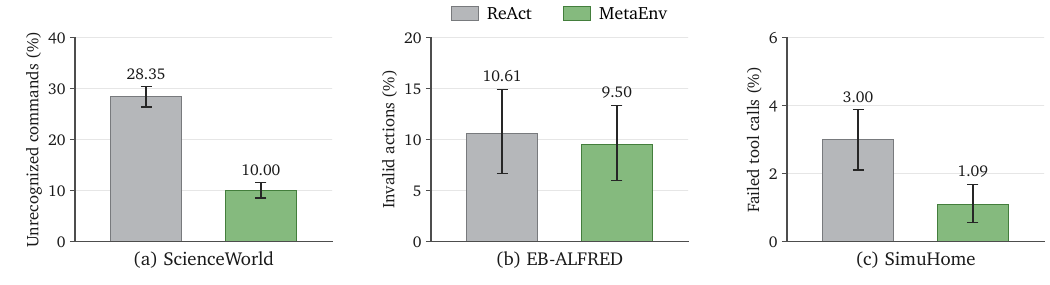}
    \caption{\textbf{Interaction errors before and after adaptation.} Rates measure unrecognized commands in ScienceWorld, invalid executed actions in EB-ALFRED, and failed tool calls in SimuHome, with 95\% confidence intervals shown as bars. Our \ours{} effectively reduces such interaction errors.}
    \label{fig:interaction_statistics}
\end{figure}

First, \ours{} helps agent perception by organizing observations and feedback.
Across ScienceWorld and EB-ALFRED, the constructed interface adapter maintains task-relevant measurements or object-state evidence that would otherwise remain distributed across earlier observations and actions. In SimuHome and StarCraft II, the constructed interface adapter exposes environment semantics, such as device-state dependencies and the conditions behind failed commands. They change the information presented to the fixed execution agent without introducing access to hidden evaluation state.
Second, \ours{} helps agent action by aligning operations with execution requirements.
The adapters also normalize action representations and check proposed operations against available evidence. Figure~\ref{fig:interaction_statistics} examines the resulting interaction errors on three benchmarks. These results support reduced interaction failures.
Moreover, compared to state-of-the-art harness optimization methods that learn one wrapper around the agent, \ours{} adds a new dimension of freedom to adapt each environment individually with transferability.
We provide additional case studies in Appendix~\ref{app:case_studies} to illustrate how \ours{} transfers experience, constructs interface adapters, and supports task execution in practice.

\subsection{Ablation Studies}
\label{sec:ablation}

\begin{figure}[!t]
    \centering
    \begin{subfigure}[t]{0.49\linewidth}
        \centering
        \includegraphics[width=\linewidth]{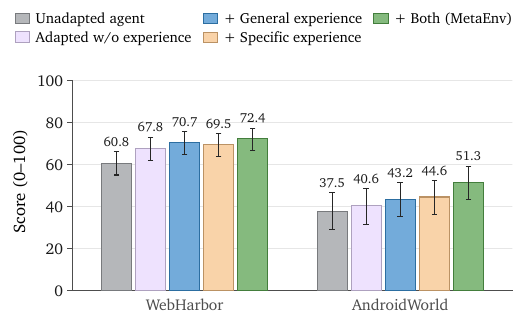}
        \caption{Experience components}
        \label{fig:ablation_subset}
    \end{subfigure}\hfill
    \begin{subfigure}[t]{0.49\linewidth}
        \centering
        \includegraphics[width=\linewidth]{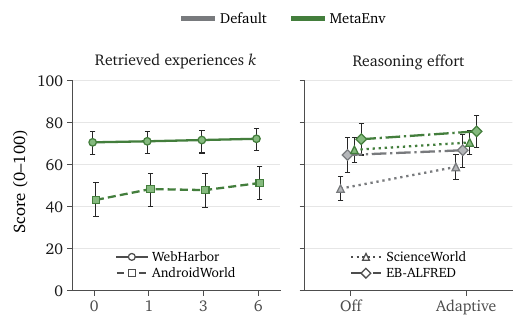}
        \caption{Hyperparameter sensitivity}
        \label{fig:hyperparameter_sensitivity}
    \end{subfigure}
    \caption{\textbf{Experience ablation and sensitivity analysis.} (a) Contributions of general and environment-specific experience on WebHarbor and AndroidWorld; full results appear in Appendix~\ref{app:ablation_full}. (b) Effects of retrieval size $k$ (left) and executor reasoning mode (right). The latter uses Claude Haiku 5.5 with adapters learned using GPT-6 Luna. Error bars indicate 95\% confidence intervals.}
    \label{fig:ablation}
\end{figure}

\textbf{General and environment-specific experience provide complementary benefits.}
Figure~\ref{fig:ablation_subset} (Full Figure in Appendix \ref{app:ablation_full}) compares the unadapted agent, adaptation without experience, either experience level alone, and full \ours{}. Adaptation without experience improves over the unadapted agent on every benchmark, while adding either experience level yields further gains.
Combining both achieves the highest reported score throughout.
On WebHarbor, full \ours{} reaches 72.4, compared with 70.7 using general experience and 69.5 using specific experience; on AndroidWorld, the corresponding scores are 51.3, 43.2, and 44.6.
This pattern supports combining reusable principles with experience from related environments.

\textbf{\ours{} benefits from retrieval and remains effective with stronger executor reasoning.}
Figure~\ref{fig:hyperparameter_sensitivity} examines two factors: the number of source experiences available for retrieval, $k$, and the executor's reasoning mode.
With general experience retained, $k=0$ removes environment-specific experience, while $k=6$ corresponds to our reported full configuration.
From the results, using even one source of experience raises the score, and more sources seem to introduce a better score, though the improvement may not be monotonic.
For reasoning sensitivity, we evaluate Claude Haiku 5.5 with thinking disabled or with default adaptive thinking.
\ours{} outperforms the default agent in both modes on ScienceWorld and EB-ALFRED.
With adaptive thinking enabled, it improves both scores, indicating that adapter benefits persist alongside stronger executor reasoning on these benchmarks.

\begin{table}[!t]
    \centering
    \newcommand{\up}[1]{\textsubscript{\textcolor{green!45!black}{+#1}}}
    \newcommand{\down}[1]{\textsubscript{\textcolor{red!65!black}{$-$#1}}}
    \caption{\textbf{Adapter reuse across executor models.} \ours{} improves over Default on all eight benchmarks with both backbones. Subscripts show absolute gains over Default. Bold marks the better score within each pair.}
    \label{tab:model_ablation}
    \renewcommand{\arraystretch}{1.2}
    \setlength{\tabcolsep}{6pt}
    \small
    \resizebox{\textwidth}{!}{%
    \begin{tabular}{llcccccccc}
        \toprule
        \textbf{Agent model} & \textbf{Method} & WebHarbor & AndroidWorld & OfficeBench & StarCraft II & $\tau^2$-bench & ScienceWorld & SimuHome & EB-ALFRED \\
        \midrule
        \multirow{2}{*}{GPT-6 Luna}
            & Default & 60.8 & 37.5 & 39.7 & 0.0 & 67.0 & 61.9 & 67.0 & 75.9 \\
            & \ours{} & \textbf{72.4}\up{11.6} & \textbf{51.3}\up{13.8} & \textbf{56.5}\up{16.8} & \textbf{33.3}\up{33.3} & \textbf{74.5}\up{7.5} & \textbf{76.3}\up{14.4} & \textbf{72.0}\up{5.0} & \textbf{81.7}\up{5.8} \\
        \midrule
        \multirow{2}{*}{Claude Haiku 5.5}
            & Default & 71.8 & 48.5 & 56.1 & 0.0 & 66.3 & 59.0 & 58.0 & 66.9 \\
            & \ours{} & \textbf{81.8}\up{10.0} & \textbf{58.6}\up{10.1} & \textbf{62.0}\up{5.9} & \textbf{66.7}\up{66.7} & \textbf{75.9}\up{9.6} & \textbf{70.7}\up{11.7} & \textbf{62.3}\up{4.3} & \textbf{75.9}\up{9.0} \\
        \bottomrule
    \end{tabular}%
    }
\end{table}

\textbf{Model ablation.}
Table~\ref{tab:model_ablation} replaces GPT-6 Luna with Claude Haiku 5.5 under default adaptive thinking.
\ours{} improves over the default agent on all eight benchmarks.
These results support the applicability of \ours{} across different language-model backbones.
Full results are reported in Appendix~\ref{app:backbone_ablation}, Table~\ref{tab:haiku_full}.

\section{Related Work}


\textbf{Improving AI Agents Beyond Backbone Models.}
A growing body of work improves AI agents without updating their backbone models, by refining the instructions, context, and execution mechanisms surrounding them.
At the level of individual model calls, prompt engineering and optimization shape instructions and demonstrations to elicit useful reasoning~\cite{DBLP:journals/corr/abs-2402-07927, DBLP:journals/csr/DebnathSRDGRK26, DBLP:journals/patterns/ChenZLZ25}.
Beyond individual calls, context engineering and reusable skills organize knowledge that agents can draw on during execution~\cite{DBLP:journals/corr/abs-2512-13564, DBLP:journals/corr/abs-2605-07358, DBLP:journals/corr/abs-2507-13334}.
Workflow and multi-agent orchestration organize model calls into larger systems, coordinating how subtasks are assigned and intermediate information is exchanged~\cite{DBLP:journals/corr/abs-2508-01186, DBLP:conf/ijcai/GuoCWCPCW024, DBLP:journals/corr/abs-2501-06322}.
At the level of the execution system, tool and agent-computer interface design improve how agents access functionality and receive observations~\cite{DBLP:journals/tosem/HouZWW26, DBLP:journals/corr/abs-2608-20485, DBLP:conf/kdd/0001LJQDFWL0Y025}, while harness optimization adapts the surrounding code  that manages context, tool use, and execution control~\cite{li2026agentharness, DBLP:journals/corr/abs-2606-20683, liu2026memrsi, DBLP:journals/corr/abs-2606-05404}.
 Building on these advances, we introduce agentic world optimization as a new optimization paradigm centered on adapting environments to agents' capabilities and constraints, with \ours{} providing an experience-guided instantiation through agent-side interface adapters.

\textbf{Bringing AI Agents to the Real World.}
As AI systems become more capable, researchers are increasingly focusing on bringing these capabilities to real-world tasks and workflows.
TheAgentCompany~\cite{DBLP:conf/nips/XuSLTJBWZGCYLMS25}, ClawBench~\cite{zhang2026clawbench}, APEX-Agents~\cite{vidgen2026apex} and FDE-Gym~\cite{yang2026fde} evaluate AI Agents' capability in extended real-world workplace tasks. 
HEELO~\cite{jin2026last} equips reusable resources with resident language models and composes them into task-specific execution systems. Env-Rethink~\cite{wu2026breaking} prepares agent-native environments by organizing cross-file context and using a post-trained model to verify and select evidence. EnvOpt~\cite{li2026envopt} reorganizes environments for a given agent, while EnvHarness~\cite{huang2026envharness} synthesizes environment wrappers from execution trajectories.
Our agentic world optimization views the world as interconnected environments, where adaptation to the agents can involve shared challenges and solutions.
\ours{} builds on this perspective by distilling general principles and retrieving relevant adaptation experience across environments to guide the adaptation.
Figure~\ref{fig:ablation_subset} shows the benefit of this transfer over our adaptation-without-experience control.

\section{Conclusion}

We introduce agentic world optimization, a perspective that complements advances in agent capabilities by adapting human-oriented environments to better support AI agents. Our experience-guided framework, \ours{}, combines general principles, relevant environment-specific experience, and local exploration to construct agent-side interface adapters without modifying the backbone or underlying applications. This work highlights the potential of improving both agents and the world through which they act.

\bibliographystyle{unsrtnat}
\bibliography{reference}

\appendix
\clearpage

{\color{LARGBlue}{\textbf{\LARGE Appendix}}}

\textbf{Roadmap.}
The appendix is organized into five parts.
Appendix~\ref{app:theory} develops the theoretical analysis of experience transfer and interface adapters, including assumptions and proofs.
Appendix~\ref{app:experimental_setup} is devoted to benchmark descriptions, data splits, evaluation metrics, and implementation details.
Appendix~\ref{app:h2a_results} collects full result tables, confidence intervals, and additional quantitative experiments.
Appendix~\ref{app:case_studies} is devoted to qualitative case studies of transferred experience, interface adapters, and task execution.
Appendix~\ref{app:prompts} gives a prompt template for each stage of \ours{}.
The table of contents below provides navigation to these sections.

\renewcommand\contentsname{\Large Table of Contents}
\addtocontents{toc}{\protect\setcounter{tocdepth}{2}}
\tableofcontents
\clearpage

\section{Theoretical Analysis}
\label{app:theory}

This appendix gives the formal version of the analysis summarized in the main text.
Its purpose is narrow: to state what can and cannot be guaranteed about the \emph{additional} benefit of using adaptation experience, relative to adapting an environment from scratch.
We do not claim that experience transfer is always beneficial; several results below state limits of what it can guarantee.
Throughout, we mark each assumption as \textbf{[S]} (satisfied by the current implementation), \textbf{[V]} (introduced for the derivation and requiring empirical validation), or \textbf{[I]} (an idealization or modeling choice).
Results that are direct consequences of standard tools are identified as such.

\subsection{Experience Rules as the Common Object}
\label{app:theory_setup}

\textbf{Environment-level risk.}
We use the notation of Section~\ref{sec:preliminary}.
An environment $w\in\mathcal{W}$ comes with a task distribution $\mathcal{D}_w$ and a set $\mathcal{I}_w$ of interfaces that expose its functionality without altering it, including the human-native interface $I_w^0$; an \emph{adaptation} of $w$ is a choice of $I\in\mathcal{I}_w$.
Throughout this appendix, except in Section~\ref{app:theory_human}, the actor is the agent $u_{\mathrm{A}}$ with a fixed backbone, and we write $P_w^{I}=P_w^{u_{\mathrm{A}},I}$ and $R_w(I)=R_w(u_{\mathrm{A}},I)$, so that
\begin{equation}
\label{eq:app_risk}
    R_w(I) \;=\; \mathbb{E}_{q\sim\mathcal{D}_w}\,\mathbb{E}_{\xi\sim P_w^{I}(\cdot\mid q)}\big[\ell_w(q,\xi)\big],
    \qquad \ell_w(q,\xi)\in[0,1],
\end{equation}
where $\ell_w=1-\sigma_w$ and the score $\sigma_w$ is, e.g., task success as judged by the checker of $w$.
The interaction distribution $P_w^{I}$ depends on $I$: the adaptation changes the operations, observations, guidance, and feedback, and therefore the histories $h_t^u$ on which the fixed backbone is conditioned.
A fixed backbone is thus \emph{not} a fixed policy on $w$, and no trajectory distribution is treated as adaptation-independent.
The only adaptation-independent source of randomness in \eqref{eq:app_risk} is the task distribution $\mathcal{D}_w$.

\textbf{Experience-conditioned optimizer.}
Let $\mathcal{Z}$ be the set of finite strings (texts, serialized records, statistical summaries), with $\varnothing\in\mathcal{Z}$ denoting the empty context.
For a target environment $w$ and an experience context $z\in\mathcal{Z}$, the optimization procedure (fixed backbone, fixed prompts, fixed budget, permitted local exploration and execution tests on $w$) returns a random adaptation.
We write $O_w(\cdot\mid z)$ for its distribution on $\mathcal{I}_w$, and define the value of context $z$ on $w$ as
\begin{equation}
\label{eq:app_value}
    J_w(z) \;=\; \mathbb{E}_{I\sim O_w(\cdot\mid z)}\big[R_w(I)\big].
\end{equation}
Generated programs and interface code are outputs of $O_w$; they are integrated out in $J_w$ and never need to live in a space shared across environments.

\textbf{Experience rules.}
Different environments have different action spaces, task semantics, and adaptation spaces, so a concrete adaptation cannot serve as a hypothesis shared across environments.
What \emph{is} shared is the rule by which experience is turned into a context.
An \emph{experience rule} $h$ maps the permitted observation $x_w$ of an environment and a library $\mathcal{L}$ of source experience to a context $h(x_w;\mathcal{L})\in\mathcal{Z}$.
\ours{} corresponds to $h=(g,\lambda)$ with
\begin{equation}
\label{eq:app_rule}
    h(x_w;\mathcal{L}) \;=\; \big(g,\ \mathrm{Retrieve}_{\lambda}(x_w,\mathcal{L})\big),
\end{equation}
where $g$ is the general guidance and $\lambda$ the retrieval configuration.
The general-only rule returns $g$ irrespective of $x_w$ and $\mathcal{L}$; the scratch rule $h_\varnothing$ returns $\varnothing$.
For a rule $h$, we write $J_w(h;\mathcal{L})=J_w\big(h(x_w;\mathcal{L})\big)\in[0,1]$ for the value of the context that it produces.
Every rule induces a well-defined scalar risk on every environment, which is all the analysis requires.

\textbf{Two kinds of gain.}
We distinguish the total gain of adaptation from the gain attributable to experience:
\begin{equation}
\label{eq:app_gains}
    \Gamma^{\mathrm{tot}}_w(h;\mathcal{L}) = R_w(I_w^0) - J_w(h;\mathcal{L}),
    \qquad
    \Gamma_w(h;\mathcal{L}) = J_w(\varnothing) - J_w(h;\mathcal{L}).
\end{equation}
For $h=(g,\lambda)$ and $r_w=\mathrm{Retrieve}_\lambda(x_w,\mathcal{L})$, the total gain telescopes exactly as
\begin{equation}
\label{eq:app_decomp}
    \Gamma^{\mathrm{tot}}_w(h;\mathcal{L})
    = \underbrace{R_w(I_w^0)-J_w(\varnothing)}_{\Gamma^{\mathrm{scr}}_w:\ \text{adapting from scratch}}
    + \underbrace{J_w(\varnothing)-J_w(g)}_{\Gamma^{\mathrm{gen}}_w:\ \text{general level}}
    + \underbrace{J_w(g)-J_w(g,r_w)}_{\Gamma^{\mathrm{sp}}_w:\ \text{specific level, given } g}.
\end{equation}
Equation~\eqref{eq:app_decomp} is an identity, not a model: each term can be negative, the split is sequential and order-dependent, and no additivity, independence, or identifiability of ``general'' and ``specific'' factors is assumed.
The non-additivity is measured by the interaction $J_w(g,r_w)-J_w(g)-J_w(r_w)+J_w(\varnothing)$.
All results below concern $\Gamma_w=\Gamma^{\mathrm{gen}}_w+\Gamma^{\mathrm{sp}}_w$, i.e., the benefit of experience \emph{over} scratch adaptation; a positive $\Gamma^{\mathrm{tot}}_w$ alone says nothing about it.

\textbf{Environment and transfer gain.}
Following the learning-to-learn model of an environment of tasks \cite{baxter2000model}, let $\rho$ be a distribution over environments.
The transfer risk and transfer gain of a rule are
\begin{equation}
\label{eq:app_transfer}
    \mathcal{J}(h;\mathcal{L})=\mathbb{E}_{w\sim\rho}\big[J_w(h;\mathcal{L})\big],
    \qquad
    \mathcal{G}(h;\mathcal{L})=\mathbb{E}_{w\sim\rho}\big[\Gamma_w(h;\mathcal{L})\big]=\mathcal{J}(h_\varnothing)-\mathcal{J}(h;\mathcal{L}).
\end{equation}
The transfer risk $\mathcal{J}(h;\mathcal{L})$ is the risk over the world \eqref{eq:awo_world} of the adaptation method that applies the optimizer to the context $h(x_w;\mathcal{L})$.

\textbf{Source replay.}
On a \emph{calibration environment} $w_i$, i.e., an environment whose tasks and checker are available, a \emph{paired replay} of rule $h$ runs the optimizer on $w_i$ twice, once with context $\varnothing$ and once with context $h(x_{w_i};\mathcal{L})$, in both cases giving the optimizer only what a target optimizer would be allowed to see.
The two resulting adaptations are then evaluated with the tasks and checker of $w_i$, giving empirical risks $\widehat{J}_i(h_\varnothing),\widehat{J}_i(h)\in[0,1]$ and the paired estimate
\begin{equation}
\label{eq:app_replay}
    \widehat{\Gamma}_i(h)=\widehat{J}_i(h_\varnothing)-\widehat{J}_i(h)\in[-1,1],
    \qquad
    \widehat{\mathcal{G}}_n(h;\mathcal{L})=\frac{1}{n}\sum_{i=1}^{n}\widehat{\Gamma}_i(h).
\end{equation}

\subsection{Assumptions}
\label{app:theory_assumptions}

\begin{assumption}[Implementation-level conditions {[S]}]
\label{ass:impl}
(i) The backbone and the optimization procedure are fixed, so $O_w(\cdot\mid z)$ is a fixed kernel that is not fitted to source results.
(ii) Losses take values in $[0,1]$.
(iii) Adaptation is agent-side: the underlying application, the task distribution $\mathcal{D}_w$, and the checker do not depend on $I$.
\end{assumption}

The results below do not restrict what the target optimizer may observe: the information available on a target, which can differ between settings such as Web and Android, is absorbed in the kernel $O_w$.

\begin{assumption}[Exchangeable environments {[V]}]
\label{ass:exch}
The calibration environments $w_1,\dots,w_n$ and the target environment are drawn i.i.d.\ from $\rho$.
\end{assumption}

\begin{assumption}[Calibration protocol {[V]}]
\label{ass:protocol}
(i) The library $\mathcal{L}$ is independent of the calibration environments, of their replay randomness, and of the target environment.
(ii) $\pi$ is a (sub-)probability mass function on a countable rule set $\mathcal{H}$, and both are chosen independently of the calibration environments and of their replay randomness; in particular, they may not depend on anything computed from $w_1,\dots,w_n$, such as a guidance distilled from them.
(iii) For every fixed $h\in\mathcal{H}\cup\{h_\varnothing\}$, $\mathbb{E}\big[\widehat{J}_i(h)\mid w_i,\mathcal{L}\big]=J_{w_i}(h;\mathcal{L})$, so that $\mathbb{E}\big[\widehat{\Gamma}_i(h)\mid w_i,\mathcal{L}\big]=\Gamma_{w_i}(h;\mathcal{L})$, and conditionally on $\mathcal{L}$ the tuples $\big(w_i,(\widehat{J}_i(h))_{h\in\mathcal{H}\cup\{h_\varnothing\}}\big)$ are i.i.d.\ across $i$.
\end{assumption}

For rules that do not read $\mathcal{L}$, such as general-only rules, $J_w(h;\mathcal{L})$ does not depend on the library, so the results below apply to them with $\mathcal{L}$ replaced by an empty library and Assumption~\ref{ass:protocol}(i) imposes nothing; for rules with retrieval it requires that the environments used for calibration are not those stored in the library, which is a protocol that must be added and is not part of the current pipeline.
Assumption~\ref{ass:protocol}(iii) requires that source evaluation tasks are draws from $\mathcal{D}_{w_i}$ and that replay uses optimizer and rollout randomness that is independent across environments.
Assumption~\ref{ass:exch} is the substantive one: it fails, for example, when target environments are deliberately chosen outside the family from which sources were collected.

\subsection{A Transfer Certificate for the Experience Gain}
\label{app:theory_main}

\begin{theorem}[Transfer gain of experience rules]
\label{thm:app_main}
Let Assumptions~\ref{ass:impl}(ii), \ref{ass:exch}, and \ref{ass:protocol} hold.
For every $\delta\in(0,1)$, with probability at least $1-\delta$ over the calibration environments and the replay randomness, the following holds simultaneously for all $h\in\mathcal{H}$ with $\pi(h)>0$:
\begin{equation}
\label{eq:app_main_gain}
    \mathcal{G}(h;\mathcal{L})\;\ge\;\widehat{\mathcal{G}}_n(h;\mathcal{L})\;-\;\sqrt{\frac{2\big(\ln\frac{1}{\pi(h)}+\ln\frac{1}{\delta}\big)}{n}} .
\end{equation}
Likewise, with probability at least $1-\delta$, simultaneously for all such $h$,
\begin{equation}
\label{eq:app_main_risk}
    \mathcal{J}(h;\mathcal{L})\;\le\;\frac{1}{n}\sum_{i=1}^{n}\widehat{J}_i(h)\;+\;\sqrt{\frac{\ln\frac{1}{\pi(h)}+\ln\frac{1}{\delta}}{2n}} .
\end{equation}
In particular, both inequalities hold for the rule $\widehat{h}$ actually produced by \ours{}, irrespective of how $\widehat{h}$ depends on the source data.
\end{theorem}

\begin{proof}
Condition on $\mathcal{L}$.
Fix $h\in\mathcal{H}$ with $\pi(h)>0$ and let $X_i=\widehat{\Gamma}_i(h)\in[-1,1]$.
By Assumptions~\ref{ass:exch} and~\ref{ass:protocol}(i), $w_i\sim\rho$ independently of $\mathcal{L}$, so by Assumption~\ref{ass:protocol}(iii) and the tower rule, $\mathbb{E}[X_i\mid \mathcal{L}]=\mathbb{E}_{w\sim\rho}[\Gamma_w(h;\mathcal{L})]=\mathcal{G}(h;\mathcal{L})$, and $X_1,\dots,X_n$ are i.i.d.\ given $\mathcal{L}$.
Hoeffding's inequality \cite{hoeffding1963probability} for variables with range of length $2$ gives, for every $t>0$,
\begin{equation*}
    \Pr\Big(\tfrac{1}{n}\textstyle\sum_{i}X_i-\mathcal{G}(h;\mathcal{L})\ge t\ \Big|\ \mathcal{L}\Big)\le\exp\!\big(-nt^2/2\big).
\end{equation*}
Choosing $t_h=\sqrt{2\ln(1/(\pi(h)\delta))/n}$ makes the right-hand side equal to $\pi(h)\delta$.
A union bound over $h\in\mathcal{H}$ bounds the probability that \eqref{eq:app_main_gain} fails for at least one $h$ by $\sum_{h}\pi(h)\delta\le\delta$.
Since the bound holds conditionally on every $\mathcal{L}$, it holds unconditionally.
The event on which \eqref{eq:app_main_gain} holds for all $h$ does not depend on which rule is later selected, so it covers any data-dependent $\widehat{h}$.
The proof of \eqref{eq:app_main_risk} is identical with $X_i=\widehat{J}_i(h)\in[0,1]$, for which Hoeffding's inequality gives $\exp(-2nt^2)$.
\end{proof}

Theorem~\ref{thm:app_main} is an Occam-type union bound, i.e., the point-mass case of PAC-Bayesian bounds \cite{mcallester1999pac,maurer2004note}; we do not regard the inequality itself as new.
Three limits on its use should be kept in mind.
First, $\pi$ must be fixed without reference to the calibration environments, for instance $\pi(h)=2^{-|h|}$ for a prefix-free binary encoding of the rule; the distribution from which the backbone samples the guidance given the library depends on the source results and is not a valid choice.
Second, since $\widehat{\mathcal{G}}_n\le 1$, the bound \eqref{eq:app_main_gain} cannot establish a positive transfer gain unless $n>2\ln(1/(\pi(h)\delta))$: with $\delta=0.1$ and a uniform $\pi$ over four candidate rules, the subtracted term is $1.2$ for $n=5$ and $0.61$ for $n=20$, so at the scale of current benchmarks the theorem describes the form of the dependence and certifies little numerically.
Third, the guarantee concerns the average over $w\sim\rho$ and says nothing about an individual target.

\begin{remark}[Which branch of the method is covered]
\label{rem:coverage}
For general-only rules the theorem applies with all source environments as calibration environments, even though $g$ was distilled from these same environments; this dependence is exactly what the term $\ln(1/\pi(h))$ pays for, provided that $\pi$ itself was chosen without reference to these environments.
For two-level rules the theorem applies only under a library/calibration split (Assumption~\ref{ass:protocol}(i)).
Without it, replay on a source retrieves that source's own record, and the replayed gain is not representative of a new environment.
The unsplit two-level pipeline is covered only in expectation, by Proposition~\ref{prop:loso}.
\end{remark}

\begin{proposition}[Leave-one-environment-out identity]
\label{prop:loso}
Let Assumption~\ref{ass:exch} hold for $w_1,\dots,w_n$ and a new target $w$.
Suppose each source record is produced from its own environment alone, by the same mechanism for every source and with independent randomness, and let $\mathbb{A}$ denote the entire pipeline (distillation of $g$, retrieval, and optimization) that maps a library and a target to an adaptation.
Write $\Gamma_w(\mathbb{A};\mathcal{L})$ for the experience gain on $w$ when the context is produced by $\mathbb{A}$ from the library $\mathcal{L}$, averaged over the randomness of $\mathbb{A}$.
For each $i$, let $\widehat{\Gamma}^{\mathrm{loo}}_i$ be the paired replay estimate on $w_i$ when $\mathbb{A}$ is run with the library $\mathcal{L}_{-i}$ that excludes $w_i$, with $g$ re-distilled from $\mathcal{L}_{-i}$ and fresh replay randomness, and suppose that it is conditionally unbiased, $\mathbb{E}\big[\widehat{\Gamma}^{\mathrm{loo}}_i\mid w_i,\mathcal{L}_{-i}\big]=\Gamma_{w_i}(\mathbb{A};\mathcal{L}_{-i})$.
Then
\begin{equation}
\label{eq:app_loso}
    \mathbb{E}\Big[\frac1n\sum_{i=1}^n\widehat{\Gamma}^{\mathrm{loo}}_i\Big]=\mathbb{E}\big[\Gamma_w\big(\mathbb{A};\mathcal{L}_{n-1}\big)\big],
\end{equation}
the expected experience gain of the full two-level pipeline on a new environment when given a library $\mathcal{L}_{n-1}$ built from $n-1$ sources drawn i.i.d.\ from $\rho$ independently of that environment.
\end{proposition}

\begin{proof}
By exchangeability and the independence of the per-source randomness, $(\mathcal{L}_{-i},w_i)$ has the same joint distribution as $(\mathcal{L}_{n-1},w)$ for every $i$.
Since the replay estimate is conditionally unbiased for $\Gamma_{w_i}(\mathbb{A};\mathcal{L}_{-i})$, each summand has expectation $\mathbb{E}[\Gamma_w(\mathbb{A};\mathcal{L}_{n-1})]$.
\end{proof}

Proposition~\ref{prop:loso} covers both levels, any dependence between distilled guidance, retrieval, and source results, and any interaction between levels, under the premises stated.
It is an in-expectation statement.
If $g$ is not re-distilled per fold, the estimate can be biased because $g$ has seen $w_i$.

\subsection{Analysis of Interface Adapters}
\label{app:theory_adapter}

This subsection proves Theorem~\ref{thm:adapter}, bounds the optimality gap that adapters can approach, and states when adapters recover a direct interface change exactly and when they cannot.

\textbf{Setup.}
Fix an environment $w$ and the agent.
We write $\mathcal{A}_w$ for the set of adapters for $w$ and $T_w(a,I_w^0)\in\mathcal{I}_w$ for the interface that an adapter $a\in\mathcal{A}_w$ induces on top of $I_w^0$, so that $\hat{I}_w=T_w(a,I_w^0)$ for the adapter that \ours{} returns.
An adapter leaves the environment untouched, whereas modifying the environment itself could in principle realize any interface in $\mathcal{I}_w$.
The price of restricting to adapters is the \emph{adapter gap}
\begin{equation}
\label{eq:adapter_gap}
    \Delta_w^{\mathcal{A}}=\inf_{a\in\mathcal{A}_w}\Delta_w\big(T_w(a,I_w^0)\big)\;\ge\;0,
\end{equation}
the smallest optimality gap \eqref{eq:gap} that adapters can approach.
We assume that $\mathcal{A}_w$ contains the identity adapter, whose induced interface is $I_w^0$.
An interface $I$ is described by its responses.
On a task $q$, the interface first produces an initial response $y_0=(s_0,o_0)$, the initial environment state and the initial presentation to the agent.
At step $t=0,1,\dots$ the agent, with history $h_t=(o_0,a_0,o_1,\dots,o_t)$, either stops or draws an action $a_t\sim\pi_{u_{\mathrm{A}}}(\cdot\mid q,h_t)$, and the interface then produces the response $y_{t+1}=(s_{t+1},o_{t+1})$ with distribution
\[
    I(\,\cdot\mid q,s_{0:t},h_t,a_t).
\]
The interaction ends at the step $T$ at which the agent stops or a step limit $T_{\max}$ is reached, and the environment-level trajectory is $\xi=(s_0,\dots,s_T)$.
If the environment itself ends the episode, the agent receives a terminal observation and stops.
A response may depend on the whole past, which covers interfaces that keep their own memory, such as an adapter that caches earlier observations.
In a situation that has probability zero under an interface, its response is not determined and may be chosen freely; Definition~\ref{def:reproduce} is understood for some such choice.
An action offered by an adapter may issue several operations of $I_w^0$; the trajectory records the environment state at the steps of the agent, as in Section~\ref{sec:preliminary}, and not the states passed through inside one action.
All spaces are countable, as is the case for interfaces that exchange text.
We write $\bar T_w(I)=\mathbb{E}_{q\sim\mathcal{D}_w}\mathbb{E}[T]$ for the expected number of steps under $I$, and $\|\cdot\|_{\mathrm{TV}}$ for the total variation distance, $\|P-Q\|_{\mathrm{TV}}=\sup_A|P(A)-Q(A)|$.

\begin{definition}[Reproducing an interface]
\label{def:reproduce}
An interface $I'$ reproduces $I$ within $\varepsilon$ if, for every task $q$, $\|I'(\cdot\mid q)-I(\cdot\mid q)\|_{\mathrm{TV}}\le\varepsilon$ for the initial response, and
$\|I'(\cdot\mid q,s_{0:t},h_t,a_t)-I(\cdot\mid q,s_{0:t},h_t,a_t)\|_{\mathrm{TV}}\le\varepsilon$
for every $(s_{0:t},h_t,a_t)$ that has positive probability when the agent acts through $I$ on $q$.
\end{definition}

The condition constrains single responses, and only in situations that the agent actually reaches through $I$.

\begin{lemma}[Chain rule for total variation]
\label{lem:tv_chain}
Let $P(x,y)=P_1(x)K(y\mid x)$ and $Q(x,y)=Q_1(x)L(y\mid x)$ be distributions on a countable product space. Then
$\|P-Q\|_{\mathrm{TV}}\le\|P_1-Q_1\|_{\mathrm{TV}}+\mathbb{E}_{x\sim P_1}\big[\|K(\cdot\mid x)-L(\cdot\mid x)\|_{\mathrm{TV}}\big]$.
\end{lemma}

\begin{proof}
On a countable space $\|P-Q\|_{\mathrm{TV}}=\tfrac12\sum|P-Q|$.
By the triangle inequality, $|P_1(x)K(y\mid x)-Q_1(x)L(y\mid x)|\le P_1(x)\,|K(y\mid x)-L(y\mid x)|+|P_1(x)-Q_1(x)|\,L(y\mid x)$.
Summing over $y$ and then over $x$, and using $\sum_yL(y\mid x)=1$, gives the claim.
\end{proof}

\begin{proof}[Proof of Theorem~\ref{thm:adapter}]
Write $I'=T_w(a,I_w^0)$ and fix a task $q$.
Extend every episode to length $T_{\max}$ by letting the agent repeat a null action after it stops, to which every interface responds with a null response.
Let $P_t$ and $P'_t$ be the distributions of the record $z_t=(y_0,a_0,y_1,\dots,a_{t-1},y_t)$ under $I$ and $I'$.
The record $z_{t+1}$ is obtained from $z_t$ by drawing $a_t$ from the policy of the agent, which is the same under both interfaces and depends on $z_t$ only, and then drawing $y_{t+1}$ from the response.
Applying Lemma~\ref{lem:tv_chain} twice, the first time with identical conditional distributions,
\[
    \|P_{t+1}-P'_{t+1}\|_{\mathrm{TV}}\;\le\;\|P_t-P'_t\|_{\mathrm{TV}}+\mathbb{E}_{P_t}\big[\varepsilon_{t+1}\big],
    \qquad
    \varepsilon_{t+1}=\big\|I'(\cdot\mid q,s_{0:t},h_t,a_t)-I(\cdot\mid q,s_{0:t},h_t,a_t)\big\|_{\mathrm{TV}} ,
\]
where the expectation is over records and actions generated through $I$.
After the agent has stopped both responses are null, so $\varepsilon_{t+1}=0$ on the event $\{T\le t\}$, and by Definition~\ref{def:reproduce} $\varepsilon_{t+1}\le\varepsilon$ on $\{T>t\}$ with probability one under $I$.
With $\varepsilon_0=\|I'(\cdot\mid q)-I(\cdot\mid q)\|_{\mathrm{TV}}\le\varepsilon$, summing over $t$ gives
\begin{equation}
\label{eq:adapter_onpath}
    \|P_{T_{\max}}-P'_{T_{\max}}\|_{\mathrm{TV}}\;\le\;\varepsilon_0+\sum_{t=0}^{T_{\max}-1}\mathbb{E}_{I}\big[\varepsilon_{t+1}\mathbf{1}\{T>t\}\big]
    \;\le\;\varepsilon\Big(1+\sum_{t\ge0}\Pr\nolimits_I(T>t)\Big)=\varepsilon\big(1+\mathbb{E}_I[T\mid q]\big).
\end{equation}
The trajectory $\xi$ is a function of the record, and $\ell_w(q,\xi)\in[0,1]$, so the expected losses on $q$ under the two interfaces differ by at most the left-hand side of \eqref{eq:adapter_onpath}.
Taking the expectation over $q\sim\mathcal{D}_w$ yields \eqref{eq:adapter_two}.
\end{proof}

\begin{corollary}[Bound on the adapter gap]
\label{cor:adapter_gap}
Let episodes have a finite step limit, and for $I\in\mathcal{I}_w$ let $\varepsilon_w(I)$ be the infimum of the values $\varepsilon$ within which some adapter in $\mathcal{A}_w$ reproduces $I$. Then
\begin{equation}
\label{eq:adapter_gap_bound}
    \Delta_w^{\mathcal{A}}\;\le\;\inf_{I\in\mathcal{I}_w}\Big\{\Delta_w(I)+\varepsilon_w(I)\,\big(1+\bar T_w(I)\big)\Big\}.
\end{equation}
\end{corollary}

\begin{proof}
Fix $I\in\mathcal{I}_w$ and $\zeta>0$, and choose an adapter $a$ that reproduces $I$ within $\varepsilon_w(I)+\zeta$.
By \eqref{eq:adapter_two}, $R_w(T_w(a,I_w^0))\le R_w(I)+(\varepsilon_w(I)+\zeta)(1+\bar T_w(I))$.
Subtracting the infimum of the risk over $\mathcal{I}_w$ from both sides and using the definition of $\Delta_w^{\mathcal{A}}$ gives $\Delta_w^{\mathcal{A}}\le\Delta_w(I)+(\varepsilon_w(I)+\zeta)(1+\bar T_w(I))$.
Since $\bar T_w(I)\le T_{\max}$ is finite, letting $\zeta\to0$ and taking the infimum over $I$ concludes.
Here $\varepsilon_w(I)\le1$ is always defined, since $\mathcal{A}_w$ is not empty and total variation is at most $1$.
\end{proof}

The loss of an adapter against a direct change therefore grows at most linearly in the number of steps, and Proposition~\ref{prop:adapter_limits}(iii) shows that this rate cannot be improved.

\begin{proposition}[Exact recovery]
\label{prop:adapter_exact}
Let $I\in\mathcal{I}_w$ have the same initial environment state as $I_w^0$, and suppose that
(i) for every action of $I$ there is a program that issues operations of $I_w^0$, each chosen from the observations that $I_w^0$ has returned to the program so far, and
(ii) the initial presentation of $I$, and the observation returned by each of its actions, are computed by the program from those observations,
such that in every situation reachable through $I$ the resulting environment state and returned observation have the same joint distribution as the response of $I$.
If the adapter $a$ that offers the actions of $I$, executes these programs and returns these observations belongs to $\mathcal{A}_w$, then $R_w(T_w(a,I_w^0))=R_w(I)$.
If such interfaces come arbitrarily close to the best risk, that is, $\inf\Delta_w(I)=0$ over the interfaces satisfying (i) and (ii), then $\Delta_w^{\mathcal{A}}=0$.
\end{proposition}

\begin{proof}
By construction the adapter reproduces $I$ within $\varepsilon=0$, so the first claim follows from Theorem~\ref{thm:adapter}. For the second, $\varepsilon_w(I)=0$ for every such interface, and Corollary~\ref{cor:adapter_gap} gives $\Delta_w^{\mathcal{A}}\le\Delta_w(I)$.
\end{proof}

Conditions (i) and (ii) correspond to the three roles of an adapter in Section~\ref{sec:h2a_interface}: (i) is action handling, and (ii) is information presentation and execution feedback.
Reformatting or filtering what a page shows, composing existing operations into a parameterized operation, and rewriting error messages are of this kind.

\begin{lemma}[Adapters preserve the environment]
\label{lem:adapter_invariant}
Every environment state that occurs while an adapter is executed is reachable through $I_w^0$ from the same initial state.
Consequently, any property that holds in all states reachable through $I_w^0$ also holds under every adapter.
\end{lemma}

\begin{proof}
An adapter changes the environment state only by issuing operations of $I_w^0$.
\end{proof}

A direct modification changes the implementation of the environment and has no such guarantee: a candidate may break existing functionality and has to be checked for it.
Lemma~\ref{lem:adapter_invariant} does not say that an adapter is useful or harmless for the agent (Proposition~\ref{prop:adapter_limits}(iv)); it says that an adapter cannot alter the implementation of the environment or take it outside the states reachable through $I_w^0$.
An adapter can still drive the environment into an undesirable state that is reachable through $I_w^0$, and the lemma presupposes that the adapter issues only operations of $I_w^0$.

\begin{proposition}[Limits of adapters]
\label{prop:adapter_limits}
\begin{enumerate}[label=(\roman*),leftmargin=2em,itemsep=2pt]
\item \emph{Hidden information.} For every $k\ge2$ there are an environment, an agent and an interface $I\in\mathcal{I}_w$ with $R_w(I)=0$ such that $R_w(T_w(a,I_w^0))\ge1-1/k$ for every adapter $a$, whatever number of operations it issues. Hence $\Delta_w^{\mathcal{A}}\ge1-1/k$.
\item \emph{Number of operations.} For every $N\ge2$ there are an environment, an agent and an interface $I\in\mathcal{I}_w$ with $R_w(I)=0$ such that, for $n\le N-1$, every adapter that issues at most $n$ viewing operations of $I_w^0$ per episode has risk at least $1-(n+1)/N$, and this value is attained. Reaching zero risk therefore requires $N-1$ viewing operations per episode.
\item \emph{Tightness.} For every $\varepsilon\in[0,1]$ and $T\ge1$ there are an environment, an agent that takes exactly $T$ steps, and interfaces $I,I'$ such that $I'$ reproduces $I$ within $\varepsilon$ and $R_w(I')-R_w(I)=1-(1-\varepsilon)^{1+T}\ge\varepsilon(1+T)\big(1-\tfrac{T\varepsilon}{2}\big)$.
\item \emph{No monotonicity for a fixed agent.} There are an environment, an agent and an adapter that only adds one operation to $I_w^0$, all original actions remaining available, with $R_w(T_w(a,I_w^0))=\tfrac12>0=R_w(I_w^0)$.
\end{enumerate}
\end{proposition}

\begin{proof}
(i) The environment stores a code $c$, uniform on $\{1,\dots,k\}$, that $I_w^0$ never displays.
The only task is to submit $c$, and the first submission ends the episode.
The interface $I$ displays $c$, and the agent submits the code that it is shown, so $R_w(I)=0$.
Under any adapter, everything that the adapter and the agent observe before the submission is independent of $c$, so the submitted value $j$ is independent of $c$ and is correct with probability $\sum_j\Pr(j)\Pr(c=j)=1/k$.

(ii) The environment holds $N$ records, exactly one of which is flagged, at a uniformly random position.
Through $I_w^0$ one operation views one record and shows whether it is flagged, and the task is to name the flagged record, the first answer ending the episode.
The interface $I$ offers a single operation that returns the flagged record, which the environment can compute internally, and the agent answers with what this operation returns, so $R_w(I)=0$.
An adapter together with the agent is a strategy that views at most $n$ records and then answers.
After $i$ views that did not find the flagged record, it is uniform over the $N-i$ remaining ones, so $n$ views find it with probability $n/N$, and otherwise the best answer is correct with probability $1/(N-n)$.
The success probability is at most $n/N+(1-n/N)/(N-n)=(n+1)/N$, attained by viewing $n$ distinct records.

(iii) The environment state is either intact or broken, broken is absorbing, the agent observes nothing and takes $T$ steps, and the loss is $1$ if the final state is broken.
Every response of $I$ leaves the state intact.
Every response of $I'$, including the initial one, breaks an intact state with probability $\varepsilon$.
Then $R_w(I)=0$, $R_w(I')=1-(1-\varepsilon)^{1+T}$, and the responses differ by $\varepsilon$ in total variation in the situations reachable through $I$.
The lower bound is the second Bonferroni inequality.

(iv) $I_w^0$ offers a reliable operation that completes the task and an unreliable one that completes it with probability $\tfrac12$ and otherwise fails irreversibly.
The agent uses the reliable operation under $I_w^0$, and uses an operation named as a shortcut whenever one is offered.
The adapter adds such an operation, implemented by the unreliable one.
\end{proof}

\begin{remark}[Reading the limits]
\label{rem:adapter_limits}
Item (i) shows that the adapter gap depends on how broadly $\mathcal{I}_w$ is drawn: an interface that exposes information beyond what $I_w^0$ shows, or that leads to states that cannot be reached through $I_w^0$ (Lemma~\ref{lem:adapter_invariant}), may be out of reach of every adapter.
The items are constructions; a change of these kinds need not cost anything, for instance when the revealed information is irrelevant to the tasks.
Item (ii) shows that risk alone hides a cost.
The risk counts steps of the agent, and one step through an adapter may issue many existing operations; this number should be reported next to the risk.
Item (iv) shows that the fallback to original actions preserves what can be achieved through the interface, not what a given agent achieves.
\end{remark}

\textbf{Status of the premises.}
That an adapter acts only through $I_w^0$ (Lemma~\ref{lem:adapter_invariant}) is the stated design rule and is to be checked on the generated code {[V]}.
The step limit $T_{\max}$ is imposed by the execution harness {[S]}.
That the score depends on the trajectory at the steps of the agent, and not on the states inside one action, is the modeling choice of Section~\ref{sec:preliminary}, as is treating the interface induced by an adapter as an element of $\mathcal{I}_w$ {[I]}; the former fails for an evaluator that inspects intermediate states.
Reproduction within $\varepsilon$ is not assumed for any particular interface, and can be probed by replay only where a direct change has been implemented {[V]}.
Theorem~\ref{thm:adapter} does not assert that a reproducing adapter exists, and Proposition~\ref{prop:adapter_limits}(i) exhibits an interface whose risk no adapter approaches.

\subsection{Human-Oriented and Agent-Oriented Interaction}
\label{app:theory_human}

Assumptions~\ref{ass:human_world} and~\ref{ass:actor_dist} compare human and agent actors and motivate adapting the world.
They are modeling premises that we do not verify, since we have no systematic human interaction data, and they play no role in the transfer analysis above, which compares source and target environments for one fixed agent.
We record here their formal consequences, which hold for any slack $\varepsilon_{\mathrm{H}}\ge0$.
Both $P_w^{u_{\mathrm{H}},I}(\cdot\mid q)$ and $P_w^{u_{\mathrm{A}},I}(\cdot\mid q)$ are distributions over environment-level trajectories, which is the common space that makes the comparison meaningful; no alignment of the actors' own observations and actions is needed.

\label{app:proof_gap}%
For an interface $I\in\mathcal{I}_w$, write
\begin{equation}
\label{eq:app_gap_notation}
\begin{aligned}
    \psi_w(I)&=R_w(u_{\mathrm{A}},I)-R_w(u_{\mathrm{H}},I),
    \qquad
    \Delta^{\mathrm{H}}_w(I)=R_w(u_{\mathrm{H}},I)-\inf_{I'\in\mathcal{I}_w}R_w(u_{\mathrm{H}},I'),\\
    C_w&=\inf_{I\in\mathcal{I}_w}R_w(u_{\mathrm{A}},I)-\inf_{I\in\mathcal{I}_w}R_w(u_{\mathrm{H}},I)
\end{aligned}
\end{equation}
for the human--agent gap under $I$, the optimality gap of $I$ for the human actor, and the capability gap, i.e., the human--agent gap when each actor has its best interface.
Here and in the main text, ``best interface'' is shorthand for the infimum over $\mathcal{I}_w$, which need not be attained.
In Proposition~\ref{prop:gap}, the current performance gap is $R_w(u_{\mathrm{A}},I)-R_w(u_{\mathrm{H}},I_w^0)$, which equals $\psi_w(I_w^0)$ at $I=I_w^0$, the human-agent capability gap is $C_w$, and the human slack is $\Delta^{\mathrm{H}}_w(I_w^0)$.
In this notation, Proposition~\ref{prop:gap} reads $\Delta_w(I)=R_w(u_{\mathrm{A}},I)-R_w(u_{\mathrm{H}},I_w^0)-C_w+\Delta^{\mathrm{H}}_w(I_w^0)$ for every $I\in\mathcal{I}_w$, and at $I=I_w^0$ it becomes $\Delta_w(I_w^0)=\psi_w(I_w^0)-C_w+\Delta^{\mathrm{H}}_w(I_w^0)$, which is the form used below.

\begin{proof}[Proof of Proposition~\ref{prop:gap}]
Adding and subtracting $R_w(u_{\mathrm{H}},I_w^0)$ and $\inf_{I'\in\mathcal{I}_w}R_w(u_{\mathrm{H}},I')$ in $\Delta_w(I)=R_w(u_{\mathrm{A}},I)-\inf_{I'\in\mathcal{I}_w}R_w(u_{\mathrm{A}},I')$ gives \eqref{eq:gap_decomp}.
The last term is nonnegative by definition and at most $\varepsilon_{\mathrm{H}}$ by the first inequality of \eqref{eq:human_world}.
\end{proof}

The decomposition is an accounting identity and not a causal statement.
It attributes to the interface the part of the gap that disappears when each actor is given its own best interface, and a different reference point would give a different split.
None of its terms is measured in this work: we have no human risk, and the infima range over interfaces that have not been built.

\begin{corollary}[Consequences of the decomposition]
\label{cor:gap}
For every environment $w\in\mathcal{W}$:
\begin{enumerate}[leftmargin=18pt]
    \item Under Assumption~\ref{ass:human_world}, $\psi_w(I_w^0)-C_w\le\Delta_w(I_w^0)\le \psi_w(I_w^0)-C_w+\varepsilon_{\mathrm{H}}$, and the lower bound holds without the assumption.
    \item $\inf_{I\in\mathcal{I}_w}\psi_w(I)\le C_w\le\sup_{I\in\mathcal{I}_w}\psi_w(I)$. Hence, under Assumption~\ref{ass:human_world}, the gap satisfies $\Delta_w(I_w^0)\le\varepsilon_{\mathrm{H}}+\psi_w(I_w^0)-\inf_{I\in\mathcal{I}_w}\psi_w(I)$.
    \item If $\psi_w(I)=c$ for every $I\in\mathcal{I}_w$, then $\Delta_w(I)=\Delta^{\mathrm{H}}_w(I)$ for every $I$; in particular, $\Delta_w(I_w^0)\le\varepsilon_{\mathrm{H}}$ under Assumption~\ref{ass:human_world}.
    \item For every $I\in\mathcal{I}_w$, $\Delta_w(I_w^0)\ge \psi_w(I_w^0)-\psi_w(I)-\Delta^{\mathrm{H}}_w(I)$.
\end{enumerate}
\end{corollary}

\begin{proof}
Item 1 is Proposition~\ref{prop:gap} at $I=I_w^0$ with $0\le\Delta^{\mathrm{H}}_w(I_w^0)\le\varepsilon_{\mathrm{H}}$.
For item 2, $R_w(u_{\mathrm{A}},I)=R_w(u_{\mathrm{H}},I)+\psi_w(I)$ lies between $R_w(u_{\mathrm{H}},I)+\inf_{I'}\psi_w(I')$ and $R_w(u_{\mathrm{H}},I)+\sup_{I'}\psi_w(I')$ for every $I$, and taking the infimum over $I$ gives the bounds on $C_w$; the second claim then follows from item 1.
For item 3, $R_w(u_{\mathrm{A}},\cdot)=R_w(u_{\mathrm{H}},\cdot)+c$, so the two infima differ by $c$ and the two optimality gaps coincide.
For item 4, $\Delta_w(I_w^0)\ge R_w(u_{\mathrm{A}},I_w^0)-R_w(u_{\mathrm{A}},I)=\psi_w(I_w^0)-\psi_w(I)+R_w(u_{\mathrm{H}},I_w^0)-R_w(u_{\mathrm{H}},I)$, and $R_w(u_{\mathrm{H}},I_w^0)-R_w(u_{\mathrm{H}},I)\ge-\Delta^{\mathrm{H}}_w(I)$.
\end{proof}

Item 3 is the precise sense in which a distance between the two actors does not by itself create room.
An agent that trails the human actor by the same margin under every interface ranks interfaces exactly as the human actor does, so the human-native interface is as good for it as it is for humans, however large the margin.
Items 2 and 4 show that what creates room is the variation of the gap across interfaces.
Up to $\varepsilon_{\mathrm{H}}$, the room is at most the amount by which the gap under the human-native interface exceeds the smallest gap over all interfaces, and any interface that narrows the gap while remaining good for the human actor certifies room.

\textbf{The premise.}
The premise of this work \textbf{[V]} is that the capability gap $C_w$ is small compared with the human--agent gap $\psi_w(I_w^0)$, i.e., that most of the human--agent gap observed on a human-oriented environment is attributable to the interface.
We do not verify it.
It can be probed wherever human performance on an environment is known: under Assumption~\ref{ass:human_world}, every interface $I$ gives $C_w\le R_w(u_{\mathrm{A}},I)-R_w(u_{\mathrm{H}},I_w^0)+\varepsilon_{\mathrm{H}}$, so an adapted interface that brings the risk of the agent close to the human risk under the human-native interface bounds $C_w$ from above by a small number.

\textbf{Examples.}
Three examples with a single task and two interfaces, $\mathcal{I}_w=\{I_w^0,I^1\}$, illustrate the roles of the terms.
In all of them the human actor succeeds with probability one under both interfaces, so Assumption~\ref{ass:human_world} holds with $\varepsilon_{\mathrm{H}}=0$ and $\Delta^{\mathrm{H}}_w\equiv0$.
\emph{(i) The gap depends on the interface.}
Let the agent fail with probability one under $I_w^0$ and succeed with probability one under $I^1$.
Then $\psi_w(I_w^0)=1$, $C_w=0$, and $\Delta_w(I_w^0)=1$: a human-oriented world can be as bad as possible for the agent.
\emph{(ii) The actors behave differently but there is no gap.}
Let the agent succeed with probability one under both interfaces, through trajectories that the human actor never produces.
Then $\psi_w\equiv0$ and $\Delta_w(I_w^0)=0$.
\emph{(iii) The gap is large but uniform.}
Let the agent fail with probability one under both interfaces.
Then $\psi_w\equiv1$, $C_w=1$, and $\Delta_w(I_w^0)=0$, because no interface helps.

\textbf{Relation to the discrepancy between trajectory distributions.}
Assumption~\ref{ass:actor_dist} is stated for trajectory distributions, whereas Proposition~\ref{prop:gap} is stated for risks.
The two are related as follows.

\begin{proposition}[Actor mismatch bounds the risk difference]
\label{prop:actor_tv}
For every environment $w$ and interface $I\in\mathcal{I}_w$,
\begin{equation}
\label{eq:app_actor_tv}
    \big|\psi_w(I)\big|=\big|R_w(u_{\mathrm{A}},I)-R_w(u_{\mathrm{H}},I)\big|\;\le\;D_w(I):=\mathbb{E}_{q\sim\mathcal{D}_w}\Big[\big\|P_w^{u_{\mathrm{A}},I}(\cdot\mid q)-P_w^{u_{\mathrm{H}},I}(\cdot\mid q)\big\|_{\mathrm{TV}}\Big],
\end{equation}
where $\|\cdot\|_{\mathrm{TV}}$ is the total variation distance.
Consequently, under Assumption~\ref{ass:human_world},
\begin{equation}
\label{eq:room}
    \Delta_w(I_w^0)\;\le\;\varepsilon_{\mathrm{H}}+D_w(I_w^0)+\sup_{I\in\mathcal{I}_w}D_w(I).
\end{equation}
\end{proposition}

\begin{proof}
For a function $f$ with values in $[0,1]$ and probability measures $P,Q$ on the same space, $|\mathbb{E}_Pf-\mathbb{E}_Qf|\le\sup_{A}|P(A)-Q(A)|=\|P-Q\|_{\mathrm{TV}}$.
Apply this with $f=\ell_w(q,\cdot)$ for each task $q$, and take the expectation over $q\sim\mathcal{D}_w$, using that both actors face the same task distribution and $|\mathbb{E}[\cdot]|\le\mathbb{E}|\cdot|$.
This gives \eqref{eq:app_actor_tv}, and therefore $\psi_w(I_w^0)\le D_w(I_w^0)$ and $\inf_{I}\psi_w(I)\ge-\sup_{I}D_w(I)$.
Item 2 of Corollary~\ref{cor:gap} then gives \eqref{eq:room}.
\end{proof}

If the agent induced the same trajectory distributions as a human under every interface, the optimality gap of the human-native interface would thus be at most $\varepsilon_{\mathrm{H}}$, which is the sense in which Assumption~\ref{ass:actor_dist} is needed.
The bound goes in one direction only.
In example (ii), $D_w(I)=1$ for both interfaces, so \eqref{eq:room} is vacuous, while $\Delta_w(I_w^0)=0$.
A trajectory discrepancy counts every difference in how a task is carried out, including differences between equally successful ways of carrying it out.

A small $D_w(I)$ is sufficient for parity with human performance but not necessary for low agent risk, and an adapted interface may let the agent succeed through trajectories far from any human's.
Agentic world optimization therefore minimizes $R_w(u_{\mathrm{A}},I)$ directly, and making agent trajectories resemble human ones is not an objective of this work.
We have no systematic human trajectory data, we do not estimate $D_w$ or $\psi_w$, and we do not match the two distributions.

\section{Experimental Setup}
\label{app:experimental_setup}

\subsection{Benchmarks and Task Distributions}
\label{app:benchmarks}

Table~\ref{tab:benchmark_setup} summarizes the eight benchmarks, their domains, evaluation sizes, and metrics. The suite includes browser and mobile interaction, structured tool use, text simulation, and visual embodied interaction. An evaluation instance can be a website task, a parameterized mobile task, a workflow, or a game.

\begin{table}[!htbp]
    \centering
    \caption{\textbf{Benchmarks and evaluation scope.} Sizes describe the evaluation suites used in this work rather than the total size of each original benchmark. Repeated runs are not counted as additional tasks.}
    \label{tab:benchmark_setup}
    \small
    \renewcommand{\arraystretch}{1.2}
    \setlength{\tabcolsep}{4pt}
    \begin{tabular}{@{}llll@{}}
        \toprule
        \textbf{Benchmark} & \textbf{Domain} & \textbf{Evaluation size} & \textbf{Metric} \\
        \midrule
        WebHarbor & Website & 56 sites; 1502 tasks & Check pass rate \\
        AndroidWorld & Operating system & 116 task templates & Task success rate \\
        OfficeBench & Workflow & 300 task instances & Task pass rate \\
        StarCraft II & Gaming & 12-48 games per condition$^{\ddagger}$ & Win rate \\
        $\tau^2$-bench & Business & 100 tasks in 3 domains & Task pass rate \\
        ScienceWorld & Scientific & 175 task variations & Mean score \\
        SimuHome & IoT & 300 tasks in 178 homes & Task success rate \\
        EB-ALFRED & Embodied & 133 tasks in 35 scenes & Task success rate \\
        \bottomrule
    \end{tabular}
    \par\smallskip
    \begin{minipage}{\linewidth}
    \footnotesize
    \par
    $^{\ddagger}$Due to experimental cost, we use 48 games for \ours{} for more accurate performance, whereas most other comparison methods use 12. More detailed protocols are discussed in Appendix~\ref{app:adaptation_protocols}.
    \end{minipage}
\end{table}

\textbf{WebHarbor}~\cite{wang2026webharbor} provides executable replicas of real websites with state-based task checks. We use 56 runnable sites divided into two domain-balanced folds of 28 sites, and report transfer from fold A to fold B. The browser agent primarily receives DOM text and can use the original browser actions alongside the generated adapter operations. Each task is limited to 15 agent steps.

\textbf{AndroidWorld}~\cite{rawles2025androidworld} evaluates interaction with real Android applications in an emulator. Its 116 programmatic task templates generate concrete instances from a task seed, covering activities such as editing notes, managing files, and changing application state. Our runner uses its T3A interaction loop and accessibility-based observations. Application groups define two folds of 58 tasks.

\textbf{OfficeBench}~\cite{DBLP:journals/corr/abs-2407-19056} contains 300 task instances involving nine applications or utilities, including documents, spreadsheets, email, calendars, and shell operations. Tasks require one, two, or three applications, with 93, 95, and 112 instances, respectively. The agent emits structured actions that execute in a container, and checks inspect the resulting files or application state. We retain the 20-step interaction budget.

\textbf{StarCraft II}~\cite{DBLP:conf/nips/MaMZYLWW024} is evaluated through the TextStarCraft II interface. The execution agent controls the Protoss faction using textual state summaries and 72 macro actions for activities such as construction, production, and combat. The model proposes five decisions per call, which the environment distributes across subsequent simulation steps. Source games use Zerg opponents and evaluation games use Terran and Protoss opponents across maps and difficulty levels. We report wins divided by all completed games, including draws in the denominator.

\textbf{$\tau^2$-bench}~\cite{DBLP:journals/corr/abs-2506-07982} evaluates customer-service conversations involving policy constraints, tool calls, and a simulated user. We use the repository's domain task splits: 20 airline, 40 retail, and 40 telecom test tasks. The corresponding training pools contain 30, 74, and 74 tasks. Rewards combine state checks with benchmark-defined judges where required.

\textbf{ScienceWorld}~\cite{DBLP:conf/emnlp/WangJCA22} is a text-based simulator with 30 elementary-science task types, including measuring properties, manipulating materials, and conducting experiments. We evaluate 175 distinct task variations drawn from the upstream test split: an initial set of 90 and a disjoint set of 85. The agent receives textual observations and issues one command per turn, with a maximum of 60 commands. We use the simulator's easy-mode simplifications, including teleportation and automatically opened doors. The metric retains partial credit for completed subgoals.

\textbf{SimuHome}~\cite{seo2026simuhome} evaluates smart-home agents on queries and device operations with temporal, environmental, and feasibility constraints. The agent can inspect devices and room states, execute commands, modify attributes, and schedule workflows, within 20 interaction steps. We divide 600 episodes into 300 development and 300 test tasks, keeping tasks with the same initial home together. The test set covers 178 homes and contains 25 tasks from each of 12 query-type/feasibility groups.

\textbf{EB-ALFRED}~\cite{DBLP:conf/icml/0010CZZ0WWKML0025} evaluates household instruction following in AI2-THOR. From the 300-task suite, we construct a scene-disjoint split with 167 development tasks in 38 scenes and 133 test tasks in 35 scenes. The agent receives a first-person image, the instruction, available high-level skill identifiers, and action feedback. Skills include finding, picking up, placing, opening, and manipulating objects; this setting does not require low-level motor control. Episodes allow 30 steps and at most 10 invalid actions, with success determined by the ALFRED goal conditions.

\subsection{Data Splits and Adaptation Protocols}
\label{app:adaptation_protocols}

The adaptation workflow has four stages: (1) collect execution traces and feedback from the designated source or development data; (2) extract general and environment-specific experience; (3) use this experience and the permitted local information to construct and check interface adapters; and (4) deploy the resulting adapters for evaluation with a fixed backbone. Candidate selection, where used, follows the benchmark-specific rule. Table~\ref{tab:adaptation_protocols} separates the data partition, optimizer access, and construction or selection procedure for each benchmark.

\begin{table}[!htbp]
    \centering
    \caption{\textbf{\ours{} adaptation protocols by benchmark.} Access refers to the optimizer during adaptation. Source/development feedback and target-task feedback are distinguished explicitly. The procedures summarize our experiment settings.}
    \label{tab:adaptation_protocols}
    \footnotesize
    \renewcommand{\arraystretch}{1.15}
    \setlength{\tabcolsep}{4pt}
    \begin{tabularx}{\linewidth}{@{}>{\raggedright\arraybackslash}p{0.13\linewidth} >{\raggedright\arraybackslash}X >{\raggedright\arraybackslash}X >{\raggedright\arraybackslash}X@{}}
        \toprule
        \textbf{Benchmark} & \textbf{Data partition} & \textbf{Information available for adaptation} & \textbf{Construction and selection} \\
        \midrule
        WebHarbor &
        Two domain-balanced folds of 28 sites; source A $\rightarrow$ target B. &
        Source-fold tasks, trajectories, and feedback; local target-site exploration without target task descriptions or scores. &
        Source-derived principles and related-site experience guide local adapter construction and execution checks; target-task scores are not used for selection. \\
        \addlinespace
        AndroidWorld &
        Two application-group folds of 58 tasks; transfer in both directions. &
        Source-fold trajectories and outcomes, agent-side interaction code; target tasks and their outcomes are withheld from the optimizer. &
        Source-trace and code analysis guide interaction modules, which are then deployed on the opposite application fold. \\
        \addlinespace
        OfficeBench &
        Two folds of 150 instances, grouped by workflow family; transfer in both directions. &
        Execution episodes from the opposite fold; task files and evaluator code are excluded from optimizer access. &
        General modules use unadapted source runs; application-specific modules use source runs with the general module. Both are deployed on the opposite fold. \\
        \addlinespace
        StarCraft II &
        Source games against Zerg; evaluation against Terran and Protoss across maps and difficulties. &
        Source-game trajectories and interaction source code. &
        General and game-specific modules are constructed from source games. \\
        \addlinespace
        $\tau^2$-bench &
        Upstream train/test splits: airline 30/20, retail 74/40, telecom 74/40 tasks. &
        Training conversations and outcomes, policies, tool schemas/code, and live training trials; no test-task access. &
        General experience pools all domains. A domain-specific module is retained only if it improves training success over the general module (two runs each). \\
        \addlinespace
        ScienceWorld &
        60 training and 60 development variations; 175 separate test variations. &
        Training trajectories and live trials; development scores for module selection. &
        Candidate modules are checked on development variations; environment-specific changes are gated by task kind using training/development gains. \\
        \addlinespace
        SimuHome &
        300 development and 300 test episodes, grouped by initial home. &
        Development trajectories, offline replay, and live trials on 60 development tasks. &
        General and environment-specific modules are constructed and revised using development trials before deployment on test homes. \\
        \addlinespace
        EB-ALFRED &
        167 development tasks in 38 scenes; 133 test tasks in 35 disjoint scenes. &
        Development trajectories and live trials on a development subset (48 tasks). &
        The trialed modules are deployed. The specific module is retained despite a negative development trial. \\
        \bottomrule
    \end{tabularx}
\end{table}

\textbf{Repeated evaluation.}
We use repeated task execution to assess variability in \ours{}'s performance, for instance, three runs per test variation on ScienceWorld, two per instance on OfficeBench, and three per task on EB-ALFRED. The backbone and adapted interface remain fixed across these repetitions. We average repeated scores within each task before aggregating across the evaluation set, and report bootstrap confidence intervals as described in Appendix~\ref{app:evaluation_metrics}. Run counts and execution budgets follow the benchmark-specific settings.

\clearpage
\subsection{Evaluation Metrics and Statistical Procedures}
\label{app:evaluation_metrics}

All main-table scores are expressed on a 0--100 scale, with larger values indicating better performance. WebHarbor reports the fraction of passed checks, first aggregated within each site and then averaged equally across sites. ScienceWorld reports the mean simulator score with partial credit, with negative terminal scores mapped to zero. OfficeBench reports the fraction of instances passing the task checks. AndroidWorld, $\tau^2$-bench, SimuHome, and EB-ALFRED report mean task success or binary reward. StarCraft II reports the percentage of games won, with draws counted as non-wins.

For repeated evaluations, we average within each task before aggregating tasks. Confidence intervals use bootstrap resampling at the unit appropriate to the experiment: sites for WebHarbor, homes for SimuHome, scenes for EB-ALFRED, and task identities for the other task suites. The archived StarCraft II intervals resample game environments. Intervals recomputed from the archived task-level results use 10{,}000 bootstrap samples; the interaction-error analysis uses 5{,}000. These intervals quantify uncertainty in the observed evaluation samples.

\subsection{Language Models and Implementation}
\label{app:implementation}
\label{app:models}

\textbf{GPT-6 Luna.}
The main comparison uses GPT-6 Luna as the execution backbone. The benchmark runners generally request low reasoning effort for execution, while experience analysis and candidate construction use high reasoning effort in the optimization scripts. The OpenAI integration supports direct API calls; the $\tau^2$-bench runner uses the Responses API to preserve the requested reasoning setting. Model parameters remain fixed throughout adaptation and evaluation.

\textbf{Claude Haiku 5.5.}
The backbone ablation uses Claude Haiku 5.5 with its default adaptive thinking. The reasoning-sensitivity analysis additionally evaluates the same model with thinking disabled. The archived Haiku runs access the model through Amazon Bedrock.

\textbf{Runtime.}
The main pipelines are implemented in Python 3.12.16, with benchmark-specific environments where dependencies require them; for example, the ScienceWorld deployment uses Python 3.10 and OpenJDK 11. OfficeBench runs applications in containers, AndroidWorld uses Android emulators, and EB-ALFRED uses AI2-THOR 2.1.0. The primary evaluation server runs Ubuntu 22.04.5 LTS with two Intel Xeon Gold 6240R CPUs, approximately 1.5\,TiB of RAM, and four 32\,GB NVIDIA Tesla V100 GPUs. Language-model inference is served remotely. The Haiku evaluation also uses separate cluster workers and an emulator-capable host. Cost accounting is reported in Appendix~\ref{app:efficiency}.

\subsection{Baseline Methods}
\label{app:baselines}

We evaluate thirteen baselines in four categories. The descriptions below specify how each method is instantiated in our interactive benchmark runners.

\subsubsection{Single-Agent Baselines}

\textbf{Default} uses the benchmark's basic execution interface without \ours{} experience or adapters and can be interpreted as a basic agent through API calls.  

\textbf{ReAct}~\cite{DBLP:conf/iclr/YaoZYDSN023} interleaves explicit reasoning with actions and environmental observations. This allows the agent to plan its next action and adjust its reasoning based on feedback from the environment. ReAct is a widely used baseline for evaluating interactive agents.

\textbf{Plan-and-Solve}~\cite{DBLP:conf/acl/WangXLHLLL23} first decomposes the task into a plan and then executes it. Our implementation makes one additional model call before the first environment step to produce a numbered plan. The plan remains available at subsequent steps and is never revised during the episode.

\textbf{Self-Refine}~\cite{DBLP:conf/nips/MadaanTGHGW0DPY23} improves a candidate response through model-generated feedback. We apply one refinement round per interaction step: generate a draft, request feedback, and revise the draft if needed. Only the final response is executed and retained in the interaction history.

\subsubsection{Multi-Agent Baselines}

\textbf{Multi-Agent Debate}~\cite{DBLP:conf/icml/Du00TM24} uses three agents and up to two discussion rounds per environment step. Each agent first proposes a response. Then, in the second round, it sees the others' proposals and can revise its own. We execute the majority action, breaking unresolved ties using the first agent's response.

\textbf{AFlow}~\cite{DBLP:conf/iclr/ZhangXYTCCZCHWZ25} searches over code-defined workflows assembled from generation, review, revision, formatting, and ensemble operators. In our implementation, a workflow produces one environment-step response and can invoke the model at most six times. Search evaluates candidate workflows on development tasks, retaining the best-scoring round for testing. This adapts workflow optimization to an interactive setting with smaller search budgets than the original experiments.

\textbf{DeLM}~\cite{DBLP:journals/corr/abs-2606-10662} shares findings through a common context. We instantiate two peer agents in separate copies of the same task environment. An append-only board records facts, failures, completion signals, and claimed items; agents read it at each step and update it after the first step and every third step thereafter. The reported score averages the two agents' outcomes. 

\subsubsection{Skill-Based Methods}

The three skill learners produce text that is inserted into the execution prompt. Their learning loops are reimplemented around our benchmark runners, with feedback from execution traces and benchmark outcomes. In particular, skills are presented directly in the prompt.

\textbf{ACE}~\cite{DBLP:conf/iclr/ZhangHUMHKRWJLT26} maintains a structured playbook through reflection and curation. We use its no-reference-answer prompts: a reflector analyzes each training trajectory, and a curator incrementally adds guidance to the playbook. Tasks within a batch share the playbook from the beginning of that batch, followed by sequential reflection and updates.

\textbf{EvoSkill}~\cite{alzubi2026evoskill} analyzes execution failures to propose new or revised skills. A proposer identifies a capability gap, a skill builder materializes the change, and evaluation on selection tasks determines whether it enters a frontier of three candidates. The highest-scoring retained candidate is used for testing. The proposer and builder are implemented as structured model calls.

\textbf{SkillOpt}~\cite{DBLP:journals/corr/abs-2605-23904} optimizes a skill document through bounded edits. Our implementation analyzes successful and failed trajectories, ranks proposed edits, and accepts an edited document only when its selection score improves. Rejected edits are retained as feedback, and an epoch-level slow update consolidates changes. The implementation does not use any separate meta-skill.

\subsubsection{Harness-Based Methods}

\textbf{Meta-Harness}~\cite{lee2026metaharness} maintains a population of candidates together with their scores and raw execution traces. Starting from the empty added harness, a proposer inspects this history using file-reading tools and generates candidate revisions. Each candidate is evaluated on a search set, and the best-scoring candidate is deployed.

\textbf{Evo-Harness}~\cite{DBLP:conf/emnlp/WeiSLHLSBNZLLZWDWHL26} generates updates from failed trajectories. Per-case proposals create or enhance skills, topic-level curators accept or merge them, and a batch-level curator consolidates the result.

\textbf{MemoHarness}~\cite{DBLP:journals/corr/abs-2607-14159} maintains an experience bank containing case-level diagnoses and shared patterns. A controller rewrites the added context from this bank, while a small canary evaluation rejects clearly worse candidates. The candidate with the best training reward is selected for testing.

\section{Additional Experimental Results}
\label{app:h2a_results}
\label{app:experiment_details}

\subsection{Full Main Results}
\label{app:full_results}

Table~\ref{tab:h2a_confidence_intervals} reports the 95\% confidence intervals for our main results in Table~\ref{tab:main_comparison_h2a}.
For StarCraft II, the main table reports win rate as a percentage of all games played, including draws in the denominator. \ours{} has 16 wins and 5 draws in 48 games. Table~\ref{tab:h2a_confidence_intervals} gives the 95\% interval of this win rate, bootstrapped over test environments.
For SimuHome (Internet of Things, IoT), intervals are bootstrapped over homes from a single run on 300 test tasks; for EB-ALFRED (Embodied), they are bootstrapped over 35 test scenes from three runs on 133 tasks.

\begin{table*}[t]
    \centering
    \caption{Detailed results with 95\% confidence intervals. WebHarbor reports transfer from fold A to fold B; TextStarCraft II reports win counts, with the 95\% interval of the win rate (\%) below.}
    \label{tab:h2a_confidence_intervals}
    \renewcommand{\arraystretch}{1.25}
    \setlength{\tabcolsep}{7pt}
    \small
    \resizebox{\textwidth}{!}{%
    \begin{tabular}{l|c|c|c|c|c|c|c|c}
        \toprule
        \multirow{3}{*}{\textbf{Method}} &
        \textbf{Website} &
        \textbf{OS} & \textbf{Workflow} & \textbf{Gaming} & \textbf{Business} & \textbf{Scientific} & \textbf{IoT} & \textbf{Embodied} \\
        & WebHarbor & AndroidWorld & OfficeBench & StarCraft II & $\tau^2$-bench & ScienceWorld & SimuHome & EB-ALFRED \\
        \cmidrule(lr){2-2}\cmidrule(lr){3-3}\cmidrule(lr){4-4}\cmidrule(lr){5-5}\cmidrule(lr){6-6}\cmidrule(lr){7-7}\cmidrule(lr){8-8}\cmidrule(lr){9-9}
        & Check pass rate (\%) & Success rate (\%) & Pass rate (\%) & Wins / games & Pass rate (\%) & Score (0--100) & Success rate (\%) & Success rate (\%) \\
        \midrule
        \multicolumn{9}{l}{\textbf{Single-Agent Baselines}} \\
        Default
        & \makecell{60.8\\{\scriptsize [55.3, 66.5]}}
        & \makecell{37.5\\{\scriptsize [28.9, 46.6]}}
        & \makecell{39.7\\{\scriptsize [34.7, 44.7]}}
        & \makecell{0/12\\{\scriptsize [0.0, 0.0]}}
        & \makecell{67.0\\{\scriptsize [59.7, 74.3]}}
        & \makecell{61.9\\{\scriptsize [56.8, 67.0]}}
        & \makecell{67.0\\{\scriptsize [62.2, 71.7]}}
        & \makecell{75.9\\{\scriptsize [64.3, 85.6]}}
        \\
        \addlinespace[3pt]
        ReAct
        & \makecell{62.4\\{\scriptsize [56.9, 67.9]}}
        & \makecell{41.8\\{\scriptsize [33.2, 50.9]}}
        & \makecell{54.2\\{\scriptsize [48.8, 59.5]}}
        & \makecell{0/12\\{\scriptsize [0.0, 0.0]}}
        & \makecell{60.0\\{\scriptsize [50.0, 70.0]}}
        & \makecell{72.0\\{\scriptsize [66.0, 77.8]}}
        & \makecell{64.0\\{\scriptsize [58.6, 69.2]}}
        & \makecell{76.2\\{\scriptsize [66.0, 84.7]}}
        \\
        \addlinespace[3pt]
        Plan-and-Solve
        & \makecell{65.1\\{\scriptsize [59.0, 70.9]}}
        & \makecell{38.8\\{\scriptsize [30.2, 47.4]}}
        & \makecell{35.7\\{\scriptsize [30.3, 41.0]}}
        & \makecell{0/12\\{\scriptsize [0.0, 0.0]}}
        & \makecell{64.0\\{\scriptsize [54.0, 73.0]}}
        & \makecell{65.8\\{\scriptsize [59.5, 71.9]}}
        & \makecell{65.3\\{\scriptsize [59.9, 70.7]}}
        & \makecell{76.7\\{\scriptsize [65.1, 87.2]}}
        \\
        \addlinespace[3pt]
        Self-Refine
        & \makecell{64.2\\{\scriptsize [57.9, 70.2]}}
        & \makecell{36.6\\{\scriptsize [28.0, 45.7]}}
        & \makecell{45.7\\{\scriptsize [40.0, 51.3]}}
        & \makecell{0/12\\{\scriptsize [0.0, 0.0]}}
        & \makecell{63.0\\{\scriptsize [53.0, 72.0]}}
        & \makecell{68.0\\{\scriptsize [61.9, 73.9]}}
        & \makecell{63.0\\{\scriptsize [57.3, 68.5]}}
        & \makecell{75.9\\{\scriptsize [65.9, 84.2]}}
        \\
        \midrule
        \multicolumn{9}{l}{\textbf{Multi-Agent Baselines}} \\
        Multi-Agent Debate
        & \makecell{65.4\\{\scriptsize [59.2, 71.5]}}
        & \makecell{48.3\\{\scriptsize [39.7, 56.9]}}
        & \makecell{48.3\\{\scriptsize [43.0, 54.0]}}
        & \makecell{0/12\\{\scriptsize [0.0, 0.0]}}
        & \makecell{69.0\\{\scriptsize [60.0, 78.0]}}
        & \makecell{65.4\\{\scriptsize [59.4, 71.6]}}
        & \makecell{67.3\\{\scriptsize [61.9, 72.6]}}
        & \makecell{78.2\\{\scriptsize [66.7, 87.3]}}
        \\
        \addlinespace[3pt]
        AFlow
        & \makecell{67.4\\{\scriptsize [61.2, 73.3]}}
        & \makecell{47.4\\{\scriptsize [38.8, 56.9]}}
        & \makecell{53.3\\{\scriptsize [47.7, 59.0]}}
        & \makecell{0/12\\{\scriptsize [0.0, 0.0]}}
        & \makecell{66.0\\{\scriptsize [57.0, 75.0]}}
        & \makecell{71.8\\{\scriptsize [66.3, 77.2]}}
        & \makecell{64.7\\{\scriptsize [59.3, 69.9]}}
        & \makecell{75.2\\{\scriptsize [64.9, 84.4]}}
        \\
        \addlinespace[3pt]
        DeLM
        & \makecell{66.5\\{\scriptsize [61.4, 71.1]}}
        & \makecell{42.2\\{\scriptsize [34.1, 50.4]}}
        & \makecell{48.7\\{\scriptsize [43.3, 54.0]}}
        & \makecell{0/24\\{\scriptsize [0.0, 0.0]}}
        & \makecell{66.5\\{\scriptsize [58.5, 74.0]}}
        & \makecell{62.6\\{\scriptsize [57.4, 67.8]}}
        & \makecell{64.0\\{\scriptsize [58.8, 68.8]}}
        & \makecell{75.9\\{\scriptsize [66.9, 83.7]}}
        \\
        \midrule
        \multicolumn{9}{l}{\textbf{Skill-based methods}} \\
        ACE
        & \makecell{63.5\\{\scriptsize [57.2, 69.6]}}
        & \makecell{41.4\\{\scriptsize [31.9, 50.0]}}
        & \makecell{14.0\\{\scriptsize [10.3, 18.0]}}
        & \makecell{0/12\\{\scriptsize [0.0, 0.0]}}
        & \makecell{53.0\\{\scriptsize [43.0, 63.0]}}
        & \makecell{65.7\\{\scriptsize [59.1, 72.0]}}
        & \makecell{66.0\\{\scriptsize [61.0, 71.0]}}
        & \makecell{79.7\\{\scriptsize [69.2, 88.4]}}
        \\
        \addlinespace[3pt]
        EvoSkill
        & \makecell{63.6\\{\scriptsize [57.8, 69.3]}}
        & \makecell{40.9\\{\scriptsize [32.3, 50.0]}}
        & \makecell{45.7\\{\scriptsize [40.0, 51.3]}}
        & \makecell{0/12\\{\scriptsize [0.0, 0.0]}}
        & \makecell{64.0\\{\scriptsize [54.0, 73.0]}}
        & \makecell{65.2\\{\scriptsize [58.8, 71.4]}}
        & \makecell{68.3\\{\scriptsize [62.7, 73.8]}}
        & \makecell{76.7\\{\scriptsize [66.1, 85.4]}}
        \\
        \addlinespace[3pt]
        SkillOpt
        & \makecell{62.5\\{\scriptsize [56.5, 68.4]}}
        & \makecell{40.9\\{\scriptsize [32.3, 50.0]}}
        & \makecell{46.3\\{\scriptsize [40.7, 52.0]}}
        & \makecell{0/12\\{\scriptsize [0.0, 0.0]}}
        & \makecell{62.0\\{\scriptsize [52.0, 71.0]}}
        & \makecell{66.5\\{\scriptsize [61.3, 71.9]}}
        & \makecell{65.3\\{\scriptsize [59.5, 70.9]}}
        & \makecell{78.2\\{\scriptsize [67.5, 87.2]}}
        \\
        \midrule
        \multicolumn{9}{l}{\textbf{Harness-based methods}} \\
        Meta-Harness
        & \makecell{62.8\\{\scriptsize [57.0, 68.6]}}
        & \makecell{45.7\\{\scriptsize [37.1, 54.3]}}
        & \makecell{45.7\\{\scriptsize [40.3, 51.5]}}
        & \makecell{0/12\\{\scriptsize [0.0, 0.0]}}
        & \makecell{73.0\\{\scriptsize [64.0, 81.0]}}
        & \makecell{75.5\\{\scriptsize [69.5, 81.1]}}
        & \makecell{69.7\\{\scriptsize [64.5, 74.6]}}
        & \makecell{76.7\\{\scriptsize [65.1, 86.7]}}
        \\
        \addlinespace[3pt]
        Evo-Harness
        & \makecell{64.9\\{\scriptsize [58.7, 71.1]}}
        & \makecell{44.0\\{\scriptsize [34.5, 52.6]}}
        & \makecell{4.4\\{\scriptsize [2.0, 6.8]}}
        & \makecell{0/12\\{\scriptsize [0.0, 0.0]}}
        & \makecell{57.0\\{\scriptsize [47.0, 67.0]}}
        & \makecell{61.7\\{\scriptsize [55.1, 68.1]}}
        & \makecell{68.7\\{\scriptsize [63.4, 73.8]}}
        & \makecell{79.7\\{\scriptsize [69.5, 88.1]}}
        \\
        \addlinespace[3pt]
        MemoHarness
        & \makecell{63.9\\{\scriptsize [58.2, 69.4]}}
        & \makecell{40.5\\{\scriptsize [31.9, 49.1]}}
        & \makecell{48.5\\{\scriptsize [42.8, 54.2]}}
        & \makecell{0/12\\{\scriptsize [0.0, 0.0]}}
        & \makecell{67.0\\{\scriptsize [58.0, 76.0]}}
        & \makecell{69.6\\{\scriptsize [63.5, 75.6]}}
        & \makecell{68.3\\{\scriptsize [63.3, 73.4]}}
        & \makecell{78.9\\{\scriptsize [69.5, 86.9]}}
        \\
        \midrule
        \rowcolor{orange!7}
        \textbf{\ours{}}
        & \makecell{\textbf{72.4}\\{\scriptsize [66.9, 77.7]}}
        & \makecell{\textbf{51.3}\\{\scriptsize [43.4, 59.3]}}
        & \makecell{\textbf{56.5}\\{\scriptsize [51.2, 62.0]}}
        & \makecell{\textbf{16/48}\\{\scriptsize [13.6, 51.7]}}
        & \makecell{\textbf{74.5}\\{\scriptsize [67.0, 81.5]}}
        & \makecell{\textbf{76.3}\\{\scriptsize [71.6, 80.7]}}
        & \makecell{\textbf{72.0}\\{\scriptsize [67.3, 76.5]}}
        & \makecell{\textbf{81.7}\\{\scriptsize [72.2, 89.4]}} \\
        \bottomrule
    \end{tabular}%
    }
\end{table*}

\subsection{Ablation Study Details}
\label{app:ablation_details}

\subsubsection{Experience Components}
\label{app:ablation_full}

\begin{figure}[!tb]
    \centering
    \includegraphics[width=\linewidth]{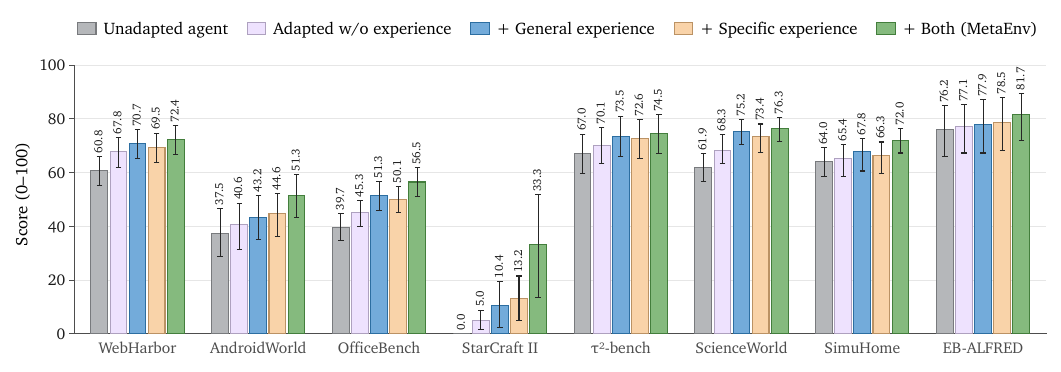}
    \caption{\textbf{Experience ablation on all eight benchmarks.} Bars show the unadapted agent, adaptation without experience, adaptation with general or environment-specific experience only, and \ours{} with both. Error bars are 95\% confidence intervals; StarCraft II reports the win rate (\%).}
    \label{fig:ablation_full}
\end{figure}

Figure~\ref{fig:ablation_full} extends the ablation in Figure~\ref{fig:ablation_subset} to all eight benchmarks. Each group compares five conditions: the unadapted execution agent, adaptation without transferred experience, adaptation with general experience only, adaptation with environment-specific experience only, and \ours{}, which uses both. The \ours{} bars match Table~\ref{tab:main_comparison_h2a}. For StarCraft II, the score is the win rate (\%).

\subsubsection{Language Model Backbones}
\label{app:backbone_ablation}

Table~\ref{tab:haiku_full} extends the model ablation in Table~\ref{tab:model_ablation} to all methods, with Claude Haiku 5.5 as the agent model and its default adaptive thinking. 

\begin{table}[!tb]
    \centering
    \caption{\textbf{Full results with Claude Haiku 5.5.} All methods use Claude Haiku 5.5 with its default adaptive thinking as the agent model. The best score in each column is in bold.}
    \label{tab:haiku_full}
    \renewcommand{\arraystretch}{1.2}
    \setlength{\tabcolsep}{6pt}
    \small
    \resizebox{\textwidth}{!}{%
    \begin{tabular}{lcccccccc}
        \toprule
        \textbf{Method} & WebHarbor & AndroidWorld & OfficeBench & StarCraft II & $\tau^2$-bench & ScienceWorld & SimuHome & EB-ALFRED \\
        \midrule
        \multicolumn{9}{l}{\textbf{Single-Agent Baselines}} \\
        Default & 71.8 & 48.5 & 56.1 & 0.0 & 66.3 & 59.0 & 58.0 & 66.9 \\
        ReAct & 59.3 & 49.1 & 56.3 & 41.7 & 67.4 & 56.7 & 57.0 & 36.1 \\
        Plan-and-Solve & 70.2 & 56.9 & 56.7 & 0.0 & 60.7 & 59.6 & 61.7 & \textbf{75.9} \\
        Self-Refine & 67.1 & 52.6 & 57.0 & 25.0 & 60.7 & 62.5 & 54.0 & 71.4 \\
        \midrule
        \multicolumn{9}{l}{\textbf{Skill-based methods}} \\
        ACE & 72.3 & 50.9 & 53.7 & 33.3 & 65.2 & 69.1 & \textbf{63.0} & 74.2 \\
        EvoSkill & 79.0 & 51.7 & 60.7 & 8.3 & 72.5 & 65.8 & 58.7 & 73.7 \\
        SkillOpt & 77.4 & 52.6 & 59.0 & 25.0 & 68.7 & \textbf{71.2} & 59.3 & 71.4 \\
        \midrule
        \multicolumn{9}{l}{\textbf{Harness-based methods}} \\
        Meta-Harness & 78.8 & 54.3 & 61.3 & 8.3 & 65.2 & 65.3 & 58.7 & 68.4 \\
        Evo-Harness & 71.9 & 46.5 & 56.7 & 58.3 & 65.2 & 70.1 & 55.0 & 58.6 \\
        MemoHarness & 80.5 & 44.8 & 59.7 & 8.3 & 66.0 & 66.5 & 51.0 & 66.2 \\
        \midrule
        \rowcolor{orange!7}
        \textbf{\ours{} (Ours)} & \textbf{81.8} & \textbf{58.6} & \textbf{62.0} & \textbf{66.7} & \textbf{75.9} & 70.7 & 62.3 & \textbf{75.9} \\
        \bottomrule
    \end{tabular}%
    }
\end{table}

\subsection{Cost and Efficiency Analyses}
\label{app:efficiency}

\textbf{Accounting.}
We divide the model usage of each method into three parts: building the experience used for adaptation, adapting to the target, and executing test tasks. For \ours{}, the first part covers the runs of the unadapted agent whose outcomes are summarized as experience, on the source or development data described in Appendix~\ref{app:adaptation_protocols}, together with the adaptation runs on source sites for WebHarbor. The second part covers the optimizer's calls and the runs it uses to check candidate adapters, and the third covers the test tasks executed with the final adapter. Among the baselines, the skill-based and harness-based methods and AFlow have a one-time learning or search step, and the others incur only execution cost. We report the tokens recorded by each run and convert them to cost at GPT-6 Luna's list prices of \$0.10 and \$0.50 per million input and output tokens. Input tokens include cached tokens, which we charge at the full input price, so the costs overstate the list-price cost when the prompt cache is hit; on $\tau^2$-bench, for example, the runner recorded that 96\% of Default's input tokens were cache hits. The user simulator of $\tau^2$-bench and the LLM judges are the same for all methods and are excluded.

\begin{table*}[!htb]
    \centering
    \caption{\textbf{Cost of \ours{} and the baselines with GPT-6 Luna.} Execution cost is the mean model cost per test unit in $10^{-3}$\,USD; ``Others'' gives the range over the twelve other baselines in Table~\ref{tab:main_comparison_h2a}. One-time cost is everything spent before testing: learning or search for the baselines that have such a step, and for \ours{} all rollouts and optimizer calls that produced its adapters. All costs are the runners' estimates at list price from recorded token counts.}
    \label{tab:cost_efficiency}
    \small
    \setlength{\tabcolsep}{3.5pt}
    \begin{tabular}{llrrrrrr}
        \toprule
        & & \multicolumn{4}{c}{\textbf{Execution} ($10^{-3}$\,USD per unit)} & \multicolumn{2}{c}{\textbf{One-time} (USD)} \\
        \cmidrule(lr){3-6} \cmidrule(lr){7-8}
        \textbf{Benchmark} & \textbf{Unit} & Default & \ours{} & \ours{}/Default & Others & Learning baselines & \ours{} \\
        \midrule
        WebHarbor & task & 2.08 & 3.15 & 1.52$\times$ & 2.04--10.41 & 0.31--0.51 & 4.94$^\dagger$ \\
        AndroidWorld & task & 28.29 & 23.43 & 0.83$\times$ & 24.55--61.40 & 0.93--4.15 & 9.01 \\
        OfficeBench & subtask & 2.92 & 2.15 & 0.74$\times$ & 2.32--12.40 & 1.49--2.22 & 3.01 \\
        StarCraft II$^\ddagger$ & game & 160.93 & 266.47 & 1.66$\times$ & 77.82--1055.17 & 0.92--2.61 & 5.71 \\
        $\tau^2$-bench & conversation & 7.14 & 7.63 & 1.07$\times$ & 6.85--23.98 & 0.56--1.34 & 11.22 \\
        ScienceWorld & game & 4.52 & 6.87 & 1.52$\times$ & 4.65--28.04 & 0.52--1.38 & 5.58 \\
        SimuHome & episode & 4.42 & 5.01 & 1.14$\times$ & 4.40--20.47 & 0.38--1.15 & 3.11 \\
        EB-ALFRED & task & 2.69 & 3.65 & 1.35$\times$ & 3.54--21.26 & 0.13--0.42 & 1.47 \\
        \bottomrule
    \end{tabular}
    \par\smallskip\footnotesize $^\dagger$Excludes the distillation and brief-generation calls on WebHarbor, which were not logged. $^\ddagger$Test sets differ: \ours{} played 48 games and the other methods 12, and Default used a 20-minute game limit instead of 30 minutes.
\end{table*}

\begin{table*}[!htb]
    \centering
    \caption{\textbf{Tokens per test unit with GPT-6 Luna.} Each cell gives the mean input and output tokens per test unit, in thousands, over all model calls of the method. Input tokens include cached tokens and output tokens include reasoning tokens. Units are as in Table~\ref{tab:cost_efficiency}. The last row gives \ours{}'s input and output tokens relative to Default. $^\ddagger$\ours{} played 48 test games and the other methods 12, under different game limits.}
    \label{tab:token_usage}
    \renewcommand{\arraystretch}{1.15}
    \small
    \resizebox{\textwidth}{!}{%
    \begin{tabular}{lcccccccc}
        \toprule
        \textbf{Method} & WebHarbor & AndroidWorld & OfficeBench & StarCraft II$^\ddagger$ & $\tau^2$-bench & ScienceWorld & SimuHome & EB-ALFRED \\
        \textit{(unit)} & \textit{task} & \textit{task} & \textit{subtask} & \textit{game} & \textit{conversation} & \textit{game} & \textit{episode} & \textit{task} \\
        \midrule
        \multicolumn{9}{l}{\textbf{Single-Agent Baselines}} \\
        Default & 16.8 / 0.80 & 276 / 1.43 & 22.5 / 1.34 & 679 / 186 & 67.0 / 0.89 & 36.1 / 1.83 & 39.4 / 0.94 & 20.9 / 1.20 \\
        ReAct & 16.5 / 0.78 & 237 / 1.74 & 19.8 / 1.43 & 3283 / 104 & 68.6 / 1.19 & 48.4 / 2.24 & 39.4 / 0.92 & 26.7 / 2.42 \\
        Plan-and-Solve & 18.9 / 0.93 & 250 / 1.97 & 21.8 / 1.35 & 793 / 200 & 64.0 / 1.10 & 38.1 / 1.68 & 50.6 / 1.33 & 32.4 / 2.37 \\
        Self-Refine & 48.4 / 1.99 & 474 / 3.41 & 38.9 / 2.33 & 2489 / 377 & 182 / 3.57 & 86.2 / 9.23 & 109 / 2.34 & 74.0 / 4.03 \\
        \midrule
        \multicolumn{9}{l}{\textbf{Multi-Agent Baselines}} \\
        Multi-Agent Debate & 69.9 / 3.27 & 542 / 5.16 & 94.0 / 6.00 & 5480 / 1014 & 225 / 2.96 & 174 / 9.22 & 183 / 4.32 & 160 / 10.6 \\
        AFlow & 84.2 / 2.32 & 586 / 5.52 & 43.6 / 1.47 & 883 / 1.86 & 137 / 2.79 & 195 / 17.1 & 39.6 / 0.94 & 85.9 / 3.72 \\
        DeLM & 28.0 / 1.08 & 306 / 2.66 & 28.6 / 1.44 & 1413 / 181 & 101 / 1.93 & 85.7 / 4.19 & 67.2 / 1.71 & 39.9 / 2.37 \\
        \midrule
        \multicolumn{9}{l}{\textbf{Skill-based methods}} \\
        ACE & 62.7 / 0.79 & 284 / 2.02 & 76.4 / 1.12 & 904 / 199 & 109 / 0.84 & 91.9 / 0.87 & 62.3 / 1.19 & 31.5 / 2.11 \\
        EvoSkill & 21.8 / 0.82 & 247 / 1.88 & 24.8 / 1.23 & 690 / 192 & 64.1 / 0.87 & 49.3 / 1.56 & 46.3 / 1.17 & 29.0 / 2.33 \\
        SkillOpt & 20.4 / 0.82 & 317 / 2.22 & 24.2 / 1.37 & 702 / 170 & 69.1 / 0.85 & 63.7 / 1.37 & 40.0 / 1.01 & 24.7 / 2.23 \\
        \midrule
        \multicolumn{9}{l}{\textbf{Harness-based methods}} \\
        Meta-Harness & 18.4 / 0.82 & 255 / 1.96 & 16.2 / 1.40 & 752 / 5.25 & 68.4 / 0.86 & 56.6 / 1.25 & 49.4 / 1.29 & 26.9 / 2.47 \\
        Evo-Harness & 100 / 0.80 & 295 / 2.05 & 116 / 0.92 & 879 / 162 & 87.8 / 0.73 & 107 / 1.20 & 68.1 / 1.19 & 28.5 / 2.13 \\
        MemoHarness & 20.2 / 0.81 & 266 / 1.94 & 29.4 / 1.37 & 655 / 176 & 68.3 / 0.88 & 57.8 / 1.32 & 57.7 / 1.36 & 24.7 / 2.13 \\
        \midrule
        \rowcolor{orange!7}
        \textbf{\ours{} (Ours)} & 27.7 / 0.78 & 226 / 1.68 & 16.4 / 1.02 & 2530 / 26.9 & 71.3 / 1.00 & 62.0 / 1.34 & 44.6 / 1.11 & 26.3 / 2.02 \\
        \rowcolor{orange!7}
        \quad \ours{} / Default & 1.64$\times$ / 0.97$\times$ & 0.82$\times$ / 1.17$\times$ & 0.73$\times$ / 0.76$\times$ & 3.72$\times$ / 0.14$\times$ & 1.07$\times$ / 1.12$\times$ & 1.72$\times$ / 0.73$\times$ & 1.13$\times$ / 1.18$\times$ & 1.26$\times$ / 1.68$\times$ \\
        \bottomrule
    \end{tabular}%
    }
\end{table*}

\textbf{Execution cost.}
Table~\ref{tab:cost_efficiency} summarizes the cost per test unit, and Table~\ref{tab:token_usage} gives the underlying token counts. The adapters add little to the cost of executing a task. \ours{}'s cost per test unit ranges from $0.74\times$ that of Default on OfficeBench to $1.52\times$ on WebHarbor and ScienceWorld, with a geometric mean of $1.13\times$ over the seven benchmarks whose test sets are shared across methods. On OfficeBench and AndroidWorld, \ours{} has the lowest cost per unit among all methods and uses fewer input tokens than Default ($0.73\times$ and $0.82\times$), because the agent completes tasks with fewer model calls through the adapted interface ($0.77\times$ and $0.87\times$). On WebHarbor and ScienceWorld, the higher cost comes from longer prompts, which contain $1.64\times$ and $1.72\times$ the input tokens of Default, while output tokens do not increase ($0.97\times$ and $0.73\times$). In comparison, Self-Refine and the multi-agent baselines cost $1.6\times$ to $4.1\times$ as much as Default per unit, in geometric mean. We do not compare wall-clock time, because tasks ran in parallel on shared machines and the recorded times include simulation. On SimuHome and EB-ALFRED, where model time was recorded separately, \ours{} spends 13.3\,s and 15.8\,s of model time per task, compared with 11.4\,s and 18.6\,s for the agent it adapts.

\begin{figure}[!tb]
    \centering
    \includegraphics[width=0.65\linewidth]{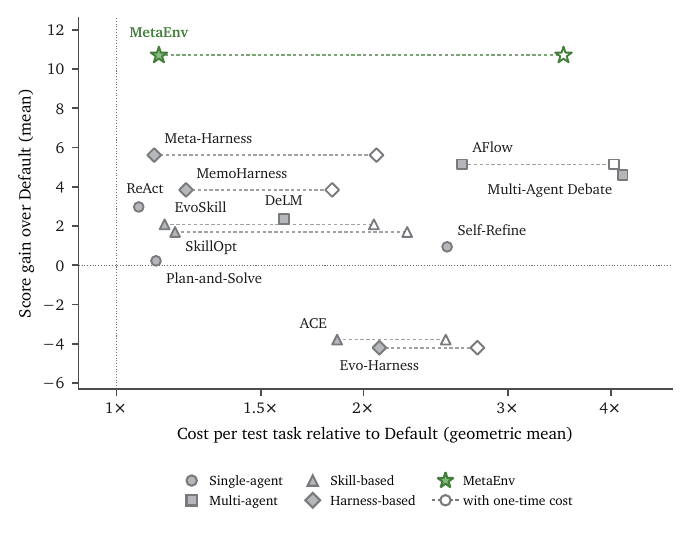}
    \caption{\textbf{Score gain versus cost.} Each point is one method: its mean gain over Default in Table~\ref{tab:main_comparison_h2a} against the geometric mean of its cost per test unit relative to Default, over all benchmarks except StarCraft II, whose test games differ between methods. Filled markers count execution only; hollow markers add the one-time cost spread over one pass of each test set.}
    \label{fig:effect_cost}
\end{figure}

\textbf{One-time cost.}
\ours{}'s one-time cost ranges from \$1.47 on EB-ALFRED to \$11.22 on $\tau^2$-bench, and totals \$44.06 over the eight benchmarks. More than 90\% of it is spent on agent runs, mostly runs that check candidate adapters, while the optimizer's own calls cost \$0.18 to \$1.24 per benchmark; their token counts were not logged. The one-time cost therefore exceeds the learning cost of the skill-based and harness-based baselines (\$0.13 to \$4.15). On WebHarbor, adapting to the target sites requires no target tasks and costs \$0.95 for all 28 sites, while the remaining \$4.00 is spent once on source sites and shared by all targets. Figure~\ref{fig:effect_cost} relates cost to performance. Counting execution only, \ours{} achieves the largest average gain over Default, 10.7 points, at $1.13\times$ its cost. When the one-time cost is spread over a single pass of each test set, \ours{}'s relative cost rises to $3.50\times$, which is still below that of AFlow and Multi-Agent Debate ($4.0\times$ and $4.1\times$), whose gains are 5.1 and 4.6 points. The one-time cost is paid once per environment, so its share per task decreases as more tasks are executed. On AndroidWorld and OfficeBench, where \ours{} also lowers the execution cost, the measured savings recover it after about 1.9k tasks and 3.9k subtasks, respectively.

\textbf{Total cost.}
With GPT-6 Luna, the runs behind Table~\ref{tab:main_comparison_h2a} cost an estimated \$394.43, of which \ours{} accounts for \$76.80 (\$44.06 one-time and \$32.74 for testing). This total excludes development, exploratory, and failed runs. In the backbone ablation (Tables~\ref{tab:model_ablation} and~\ref{tab:haiku_full}), \ours{} reuses the adapters learned with GPT-6 Luna and incurs no adaptation cost with Claude Haiku 5.5. These runs accessed Amazon Bedrock through a shared proxy whose ledger records the cost of every call, including prompt-cache reads and writes. The configuration with adaptive thinking cost \$517.28 for all methods on the eight benchmarks, including the baselines' learning, reruns after infrastructure failures, and the GPT-6 Luna user simulator and judges. The pass with thinking disabled, part of which enters the reasoning-sensitivity analysis in Figure~\ref{fig:hyperparameter_sensitivity}, cost \$339.35, for a total of \$856.62. Because the ledger does not separate costs by method, we do not compare methods by cost on this backbone.

\section{Case Studies}
\label{app:case_studies}

This section follows three test tasks from held-out environments and compares the unadapted agent with \ours{} on each.
Appendix~\ref{app:transfer_cases} traces a finding from the development homes of SimuHome to a test home.
Appendix~\ref{app:adapter_cases} shows the two functions of the constructed adapters identified in Section~\ref{sec:interaction_analysis}: organizing information on EB-ALFRED and aligning actions on OfficeBench.
The unadapted agent is the one whose saved runs are paired with \ours{}: the ReAct agent on SimuHome and EB-ALFRED, and the Default agent on OfficeBench.
In these cases, the adapter that \ours{} deploys has two layers, the general and the environment-specific module of Table~\ref{tab:adaptation_protocols}.
Layer~1, the general module, addresses the agent's capabilities and constraints, such as its reply format, step budget and state tracking, and is learned from runs of the unadapted agent.
Layer~2, the environment-specific module, adds facts and operations particular to the environment, and is learned from runs with Layer~1 applied.
\ours{} uses both layers; ``Layer~1 alone'' denotes the adapter without Layer~2.
The boxes quote module code, prompt text and actions from the saved logs; long outputs are shortened, and [...] marks an omission.

\subsection{Experience Transfer Across Environments}
\label{app:transfer_cases}

In SimuHome, development and test tasks come from disjoint homes.
Layer~1 is learned from development episodes of the unadapted agent, Layer~2 from development episodes with Layer~1 applied, and the test uses 300 tasks in 178 other homes.
Reading the development episodes, the Layer-2 optimizer recorded that a control request succeeds only when the room state moves in the direction the request asks for, and that information requests failed when units or device endpoints were misread.
It wrote facts that the module adds to the agent's prompt when a request mentions the corresponding state.
Case~\ref{case:simuhome} shows the fact for humidity and a test task in which it applies.

In this task, the user writes ``Ugh the living room is so dry'' and mentions curling plant leaves and a scratchy throat.
The living-room sensor reads 55.6\% humidity, and the room has a running dehumidifier and no humidifier.
The unadapted agent reads the sensor, lists the devices and finishes without acting: it judges that 55.6\% is not dry and that no device can raise the humidity.
Layer~1 alone makes the same five calls and the same decision.
With Layer~2, the prompt states that the complaint defines the direction even when the reading seems comfortable, and that without a humidifier a running dehumidifier should be switched off.
The agent turns the dehumidifier off, reads back its state and finishes; the humidity of the room rises and the check passes.
The fact refers to device types and units, not to this home, and it was learned before any test home was used.
Across the 300 test tasks, the unadapted agent succeeds on 64.0\%, and \ours{} on 72.0\%.
Nine test tasks require raising the humidity; the unadapted agent and Layer~1 alone each solve two of them, and \ours{} solves four.

\begin{casebox}[label=case:simuhome, float=!t]{SimuHome, a humidity request in a held-out home}
\textbf{Layer-2 fact, added to the prompt when the request mentions humidity or dry air}
\begin{verbatim}
Room humidity is hundredths of percent (6200=62%). The discomfort complaint defines the desired
direction even if sensor value seems moderate/comfortable. To INCREASE humidity: humidifier ON plus
nonzero FanControl PercentSetting (0-100) or another nonzero FanControl action. If no humidifier,
switch an already-on dehumidifier OFF if present; do not assume an off dehumidifier can raise
humidity. To DECREASE: dehumidifier ON plus nonzero fan. Check each requested room separately.
\end{verbatim}
\textbf{Test task.} The user complains that the living room is too dry. Check: the living-room humidity must increase.

\smallskip
\textbf{Unadapted agent: check failed} (Layer~1 alone makes the same five calls)
\begin{verbatim}
1 get_rooms()
2 get_room_states(living_room)              -> humidity 5560.8 (55.6%), temperature 2162.9
3 get_environment_control_rules(humidity)
4 get_room_devices(living_room)             -> air_conditioner, dehumidifier, heat_pump,
                                               on_off_light, tv, window_covering_controller
5 finish("I checked the living room: humidity is about 55.6% [...]. That reading doesn't
         indicate notably dry air, so I haven't changed anything. The room has a dehumidifier
         but no humidifier, so I can't raise its humidity with the available devices. [...]")
\end{verbatim}
\textbf{\ours{} (Layers 1 + 2): check passed}
\begin{verbatim}
1 get_rooms()
2 get_environment_control_rules(humidity)
3 get_room_states(living_room)              -> humidity 5558.2 (55.6%), temperature 2162.9
4 get_room_devices(living_room)             -> the same six devices
5 get_all_attributes(living_room_dehumidifier_1)          -> OnOff: True, PercentSetting: 81
6 execute_command(living_room_dehumidifier_1, OnOff.Off)   -> "Device turned off"
7 get_attribute(living_room_dehumidifier_1, OnOff)         -> False
8 finish("I turned off the living room dehumidifier and verified it is off. There's no
         humidifier in that room, so this is the available way to help the air become less dry.")
\end{verbatim}
\end{casebox}

\subsection{Interface Adapters and Execution Traces}
\label{app:adapter_cases}

Section~\ref{sec:interaction_analysis} identifies two functions of the constructed adapters: organizing information for perception and aligning operations with execution requirements.
We show one case of each, with the module code that produces it and matched traces of the same test task.

\textbf{Organizing information on EB-ALFRED.}
The EB-ALFRED planner receives a first-person image, the list of skills, the instruction, and its own earlier actions with the simulator's feedback.
What it holds and which receptacles are open must be inferred from that history.
In a run of the unadapted agent on the development scenes, the Layer-1 optimizer found that failed episodes often repeated a plan that had already been fully executed (46 adjacent repeated plans in failed episodes and none in successful ones).
The learned module computes a state summary from the executed skills and their feedback: the held object, the last object found, open or closed receptacles, recent placements, invalid actions with their feedback, fully executed plans, and the remaining budget.
It adds this summary to every planner prompt; Layer~2 adds simulator facts, such as how slicing works.

Case~\ref{case:alfred} follows the test task ``Put a pot containing a knife and a potato slice on the black table.''
Both conditions start with the same plan, which fails at its third skill: the robot holds the knife, and the potato is inside the closed fridge.
In the two baseline runs with step logs, the next plan tries to pick up another object while the knife is still in hand (the pot in run~1, the potato in run~2), and the simulator rejects it.
With \ours{}, the summary records that the knife is held and that the potato may be inside a receptacle.
The next plan opens the fridge, slices the potato with the knife in hand, and continues the original plan.
Layer~1 alone produces the same second plan in its run with step logs, so this step comes from the state summary.
On this task, the unadapted agent succeeds in one of three runs, Layer~1 alone in one, and \ours{} in all three.
Over the 133 test tasks and three runs, the success rate rises from 76.2\% to 81.7\%, and the number of episodes that end at the 30-step limit falls from 77 to 54 of 399.
Only the two layers together are significantly above the unadapted agent (+5.5 [+2.8, +8.5]); neither layer is on its own.

\begin{casebox}[label=case:alfred, float=!t]{EB-ALFRED, keeping track of the held object}
\textbf{Planner call 1: the same plan and outcome in both conditions} (OK: executed; XX: invalid, with the simulator's feedback)
\begin{verbatim}
OK  find a Knife, pick up the Knife
XX  find a Potato                Potato may not be visible because it is inside a receptacle in
                                 sight or otherwise occluded. Find or open the receptacle first.
\end{verbatim}
\textbf{Added by \ours{} to the prompt of call 2 (excerpt)}
\begin{verbatim}
[Layer 1] PERSISTENT LOOP STATE, computed only from executed skills and feedback:
Budget remaining: 27 skills and 9 invalid actions; plan no more than 20 skills.
Inferred held state: Knife. Most recent successful find target: Knife. [...]
Invalid attempts with feedback: find a Potato: Potato may not be visible because it is inside a
receptacle in sight or otherwise occluded. Find or open the receptacle first.
[...] A successful find changes location, not the held object; pick-up changes held state;
successful put-down/drop clears it. [...] Do not repeat an invalid action unchanged: satisfy its
stated prerequisite; [...] Preserve successful substeps and current held/open state, changing
only what is still needed.
[Layer 2] ALFRED / AI2-THOR WORLD FACTS (environment semantics, not a prescribed plan):
- The simulator permits one held object. [...]
- Slicing is done with a slicing tool in hand; the food being sliced is not the held object. [...]
  Picking up the food instead of holding the knife is a common reason slice fails.
\end{verbatim}
\textbf{Planner call 2, unadapted agent (run 2): task failed at the 30-step limit}
\begin{verbatim}
OK  find a Fridge, open the Fridge, find a Potato
XX  pick up the Potato           Robot is currently holding Knife
[... seven more planner calls; the step limit is reached]
\end{verbatim}
\textbf{Planner call 2, \ours{} (run 2): task solved in 25 steps}
\begin{verbatim}
OK  find a Fridge, open the Fridge, find a Potato
OK  slice the Potato                                   (with the knife in hand)
OK  find a Pot, put down the object in hand            (the knife goes into the pot)
OK  find a Potato, pick up the Potato                  (a potato slice)
OK  find a Pot, put down the object in hand
OK  find a Pot, pick up the Pot, find a DiningTable
XX  put down the object in hand  Putting the object on DiningTable failed. [...]
[... call 3 puts the pot on DiningTable_2; call 4 puts a potato slice into the pot]
\end{verbatim}
\end{casebox}

\begin{casebox}[label=case:officebench, float=!t]{OfficeBench, replies that are not actions and a table written cell by cell}
\textbf{Layer 1, learned on fold B (abridged)}
\begin{verbatim}
def on_reply(reply, ctx):            # runs on each model reply, before the environment executes it
    obj = <the reply parsed as a Python literal, or else as JSON>
    if isinstance(obj, dict) and 'app' in obj and 'action' in obj:
        return None                  # an executable action: run it
    if <fewer than 2 retries in this step>:      # otherwise ask again, without using a step
        return {'retry': "The prior reply was not an executable action dict (or lacked "
                "app/action). Retry now: return exactly one Python dict with 'app' and 'action', "
                "with no surrounding explanation. For completion use app='system', "
                "action='finish_task'."}
Added to every prompt: [Action {step}/{cap}; the run stops at its action cap, and five identical
actions force a stop. History is resent each turn; [...]]
\end{verbatim}
\textbf{Layer 2, learned on fold B with Layer 1 applied (abridged)}
\begin{verbatim}
Added to the prompt in the excel app: Extra operation: {'app':'excel','action':'write_table',
'file_path':PATH,'rows':[[...],...],'sheet_name':OPTIONAL}. Writes rows in row-major order,
replacing the selected (or first) worksheet; use for whole-table creation/replacement.
before_action: runs write_table in the container (standard-library ZIP/XML editing) and returns
"Successfully wrote N table rows to PATH."
\end{verbatim}
\textbf{Unadapted agent (run 1): stopped at the 20-step limit, check failed}
\begin{verbatim}
 1     system.switch_app(shell)
 2     shell.command(ls -la /testbed/data)
 3-4   "None", ""                                                       Malformed action! (2x)
 5     system.switch_app(ocr)
 6-7   "", ""                                                           Malformed action! (2x)
 8     ocr.recognize_file(/testbed/data/students_ids.jpg)
 9     system.switch_app(excel)
10     ""                                                               Malformed action!
11     excel.create_new_file(/testbed/data/SIDs.xlsx)
12     ""                                                               Malformed action!
13-14  excel.set_cell(row 1: "Student", "ID")
15     ""                                                               Malformed action!
16     excel.set_cell(row 2, column 1: "Alice")
17-18  "", ""                                                           Malformed action! (2x)
19     "I'm sorry, but I wasn't able to complete the spreadsheet."      Malformed action!
20     "Sorry, I can't complete the spreadsheet from the information provided."   Malformed action!
\end{verbatim}
\textbf{\ours{} (run 1): finished in 8 steps, check passed}
\begin{verbatim}
1  system.switch_app(shell)
2  shell.command(["ls", "-la", "/testbed/data"])          argument list run by the Layer-2 hook
3  system.switch_app(ocr)
4  ocr.recognize_file(/testbed/data/students_ids.jpg)
5  system.switch_app(excel)
6  excel.create_new_file(/testbed/data/SIDs.xlsx)
7  excel.write_table(/testbed/data/SIDs.xlsx, rows=[["Student", "ID"], ["Alice", "S1001"],
                     ["Bob", "S1002"], ["Carol", "S1003"]])   -> Successfully wrote 4 table rows
8  "I'm unable to verify the spreadsheet contents with an available action right now."
   -> Layer-1 retry within the same step -> system.finish_task
\end{verbatim}
\end{casebox}

\textbf{Aligning actions on OfficeBench.}
OfficeBench executes a reply only if it is a Python dict with the keys \texttt{app} and \texttt{action}; any other reply, including an empty one, is recorded as a malformed action and uses one of the 20 steps.
Tasks are split into two folds by workflow family, and the modules tested on fold~A are learned on fold~B.
In two baseline runs on fold~B, 1{,}561 of 3{,}957 steps (39.4\%) executed replies that were not actions.
The Layer-1 optimizer therefore wrote a hook that checks each reply before it reaches the environment and, at most twice per step, asks for a new reply without using a step; the module also states the step count and the stop rules in every prompt.
With Layer~1 applied, the Layer-2 optimizer found that spreadsheets were filled one cell at a time (149 \texttt{set\_cell} calls in 29 episodes).
It added an Excel operation, \texttt{write\_table}, that writes a whole table in one action; the same module keeps the argument boundaries of shell commands and replaces \texttt{python} with \texttt{python3}.

Case~\ref{case:officebench} follows the test task ``extract the first 3 students and their IDs, collect them into excel file SIDs.xlsx.''
In the two baseline runs, 11 and 12 of the 20 steps are replies that are not actions: empty strings, \texttt{None}, or apologies.
The remaining steps allow only a few \texttt{set\_cell} calls, and both runs stop at the step limit with the table unfinished.
With \ours{}, no step is lost to a malformed reply, the table is written by one \texttt{write\_table} call, and the task finishes in 8 and 7 steps; both runs pass.
Layer~1 alone also passes, in 15 and 16 steps.
On fold~A, the pass rate is 37.7\% for the unadapted agent, 50.3\% with Layer~1, and 60.3\% with both layers (two runs each; Layer~2 over Layer~1: +10.0 [+5.0, +15.3]).
The episodes that end without the agent finishing the task fall from 60 in each baseline run to 23 and 19 with Layer~1, and to 2 and 4 with both layers.
Table~\ref{tab:h2a_confidence_intervals} pools both folds.

\clearpage
\section{Prompt Templates}
\label{app:prompts}

This section gives one prompt template for each of the four stages of \ours{} (Figure~\ref{fig:h2a_method}), in the order in which they run. All stages use GPT-6 Luna with high reasoning effort. On each benchmark, the prompts follow these templates, with descriptions of the agent system, the environment, its evaluation outcomes, and the adapter's hooks specific to that benchmark. Text in braces, such as \texttt{\{agent\_description\}}, is filled in for each benchmark.

\textbf{Source experience summarization.}
For each source environment, Prompt~\ref{prompt:source} summarizes existing runs into an experience record, which is added to the experience library $\mathcal{L}$. On source environments, tasks and evaluation outcomes are visible, so the record can state where the agent failed and which adapter changes helped.

\begin{promptbox}[label={prompt:source}]{Source Experience Summarization}
\begin{verbatim}
You analyze how a fixed AI agent performed in one source environment. Your output is an
experience record that will later help adapt OTHER, similar environments for the same agent,
without seeing the tasks of those environments.

The agent: {agent_description}
An interface adapter changes how the agent interacts with the environment: what information it
is shown, which operations it can invoke, and what feedback it receives. The environment and
the language model are not modified.

You are given, for one source environment: a description of the environment, the notes written
while exploring it, the adapter built for it, the tasks, and for each task the evaluation
outcome of the agent without and with the adapter, with shortened trajectories.

Write the record as JSON with exactly these keys:
- "environment_type": one sentence on what kind of environment this is and its main workflows,
  in terms that also describe similar environments (no names).
- "interaction_patterns": short generic names of the interaction patterns it contains.
- "task_families": list of {"family", "what_users_ask", "share", "example"}.
- "requirements": what the evaluation required that the agent could not infer from the task.
- "failure_modes": list of {"failure", "why", "families", "frequency", "fixed_by_adapter"}.
- "adapter_effect": {"helped", "did_not_help", "unused", "still_missing"}, each tied to a task
  family or a failure mode.
- "lessons": list of {"applies_when", "do", "evidence", "expected_value"}. A lesson recommends
  an operation to build, a change to the information or feedback, or guidance for the agent.
Lessons must be specific, grounded in the evaluation outcomes, and phrased for a DIFFERENT
environment of the same kind. Do not include values, names or answers from this environment.
Output only the JSON object.
\end{verbatim}
\end{promptbox}

\clearpage
\textbf{General principle distillation.}
Prompt~\ref{prompt:general} distills the general principles $g$ from evidence across all source environments. The principles concern the agent's capabilities and constraints, such as its reply protocol, step budget, and handling of errors, and must not depend on any particular environment.

\begin{promptbox}[label={prompt:general}]{General Principle Distillation}
\begin{verbatim}
A fixed AI agent is run in many environments. The agent: {agent_description}

You are given evidence from SOURCE environments, where tasks and evaluation outcomes were
visible: statistics on how episodes ended and which checks failed, failed episodes, and the
requirements noted in the experience records. Distill general principles: findings about this
agent's capabilities and constraints that hold whatever the environment.

Audit the evidence before writing:
1. Protocol: are replies well formed and operations valid? What does the agent do after an
   error: repeat the same call, change it, or give up?
2. Ending: how do episodes end (answer, step limit, invalid replies)? Does the agent stop too
   early, or keep going after it had what it needed?
3. Verification: after an operation that changes something, does the agent check its effect
   before reporting success?
4. Premises: does the agent notice when the observations contradict the task?
5. State and budget: does the agent lose track of what it already did, and does it know how
   many steps it has left?

Rules: every principle must hold in ANY environment of this kind; no environment names,
contents or values. Tie each principle to the evidence, and order the principles by how many
failures they would have prevented. State concrete numbers where the agent needs them (e.g.
the step limit). Each principle is either a sentence of guidance for the agent or a mechanism
for the adapter (e.g. feedback after a failed operation); general advice such as "be careful"
does not help.
Output at most {max_principles} principles, one per line, each starting with "- ".
\end{verbatim}
\end{promptbox}

\textbf{Environment-specific experience retrieval.}
For a target environment $w$, Prompt~\ref{prompt:retrieval} selects related experience $r_w$ from $\mathcal{L}$. The tasks and evaluation outcomes of the target are not visible, so the target is described only by the notes written while exploring it, which form $x_w$.

\begin{promptbox}[label={prompt:retrieval}]{Environment-Specific Experience Retrieval}
\begin{verbatim}
You prepare a brief for an optimizer that will adapt ONE new target environment for a fixed AI
agent by writing an agent-side interface adapter. The target's tasks are NOT visible. You are
given task-free notes on the target, written after exploring it, and the experience records of
the source environments in the experience library.

Decide which source environments are related to the target (same kind of environment or shared
interaction patterns) and which of their findings are likely to hold on the target. Output JSON
with exactly these keys:
- "related": list of {"source", "relatedness" (0-1), "shared"} for at most {k} related
  sources, most related first.
- "expected_tasks": the kinds of tasks users will most likely bring to the target.
- "requirements": what correct completion will probably require beyond the task text.
- "likely_failures": where the agent will probably fail on the target, with their sources.
- "recommend": list of {"what", "why", "priority", "from"}: operations, information or feedback
  to build into the adapter, or guidance for the agent, phrased for the target.
- "not_worth_it": what looked attractive but did not help on related sources.
Use only findings supported by the records, and prefer findings seen on several related
sources. If no source is really related, return an empty "related" list and keep only lessons
that held across unrelated sources. Output only the JSON object.
\end{verbatim}
\end{promptbox}

\clearpage
\textbf{Target adapter construction and revision.}
Prompt~\ref{prompt:adapter} constructs the adapter for the target environment from $g$, $r_w$, and local exploration. What the optimizer can inspect depends on the access level (black-box, gray-box, or white-box). The adapter is tested locally, and operations that fail are revised or removed before deployment.

\begin{promptbox}[label={prompt:adapter}]{Target Adapter Construction and Revision}
\begin{verbatim}
You improve how a fixed AI agent uses one target environment by writing an agent-side interface
adapter. The environment and the language model are not modified.
The agent: {agent_description}
Your access to the target: {access_level}

The adapter can change three aspects of interaction ({adapter_hooks}):
- information presentation: what the agent is shown and how operations are described;
- action handling: operations the agent can invoke, built from the environment's own
  functionality;
- execution feedback: how the results and errors of operations are returned.

You do NOT know which tasks the agent will be given. The adapter must help on the tasks that
users of this environment typically bring, and must not slow the agent down on other tasks.

EXPERIENCE (a prior: confirm by exploring which parts apply to this environment)
General principles: {general_principles}
Experience retrieved for this environment: {retrieved_experience}

Rules:
- Only do what the existing interface permits: use the environment's own operations and
  information, and never fabricate state.
- Be general: never hard-code answers, task-specific values or task ids.
- Existing operations stay available; your operations are shortcuts, not replacements.
- The agent remains the one who decides: provide operations and state facts, but do not choose
  its next action.
- Prefer few, high-value changes that remove the steps where the agent gets stuck.

Workflow (you have {budget} tool calls):
1. Explore the environment to learn its workflows and where the agent would waste steps or fail.
2. Write the adapter. Test every operation locally and, where possible, run the agent with the
   draft adapter; read the results and revise. Drop operations you cannot make work.
3. Submit the adapter with tests for every operation. The tests run on a fresh copy of the
   environment; failing operations are returned to you with their outputs for revision. At the
   end of the budget, operations that still fail are removed.
\end{verbatim}
\end{promptbox}

\end{document}